\documentclass[10pt,twocolumn,letterpaper]{article}
\usepackage[margin=1in,columnsep=0.25in]{geometry}
\usepackage[T1]{fontenc}
\usepackage[utf8]{inputenc}
\usepackage{times,courier}
\input{glyphtounicode}
\IfFileExists{glyphtounicode-cmex.tex}{\input{glyphtounicode-cmex.tex}}{}
\usepackage{microtype}
\usepackage[dvipsnames]{xcolor}
\usepackage{graphicx}
\usepackage{amsmath,amssymb}
\usepackage{booktabs}
\usepackage[numbers,sort&compress]{natbib}
\usepackage[hyphens]{url}
\usepackage[format=plain,labelformat=simple,labelsep=period,font=small]{caption}
\usepackage[font=footnotesize,skip=3pt,subrefformat=parens]{subcaption}
\usepackage[shortlabels,inline]{enumitem}
\usepackage{pifont}
\usepackage{fvextra}
\usepackage{titlesec}
\usepackage{placeins}
\titleformat{\section}{\normalfont\large\bfseries}{\thesection.}{0.5em}{}
\titleformat{\subsection}{\normalfont\fontsize{11}{13}\selectfont\bfseries}{\thesubsection.}{0.5em}{}
\titlespacing*{\section}{0pt}{9pt plus 2pt minus 1pt}{5pt}
\titlespacing*{\subsection}{0pt}{7pt plus 2pt minus 1pt}{4pt}
\titlespacing*{\paragraph}{0pt}{6pt plus 1pt minus 1pt}{0.75em}
\definecolor{linkblue}{rgb}{0.16,0.35,0.55}
\usepackage[breaklinks,colorlinks,allcolors=linkblue]{hyperref}
\newcommand{\yesmark}{\ding{51}}
\newcommand{\vdsgPartial}{$\sim$}
\setlist[itemize]{noitemsep,leftmargin=*,topsep=0.2em}
\setlist[enumerate]{noitemsep,leftmargin=*,topsep=0.2em}
\title{VDSG: Towards Comprehensive Dense Video Caption Evaluation for Vision-Language Models via Video Directed Scene Graphs}
\author{%
  Runpeng Wang$^{1,2}$\quad
  Ruibin Wang$^{2}$\quad
  Xinhai Zhao$^{2}$\quad
  Wenming Yang$^{1}$\thanks{Corresponding author.}\\[0.5em]
  {\normalsize $^{1}$Tsinghua University\quad $^{2}$Huawei Foundation Model Department}\\[0.35em]
  {\small\texttt{wangrp25@mails.tsinghua.edu.cn}\quad
  \texttt{yang.wenming@sz.tsinghua.edu.cn}}%
}
\hypersetup{pdfauthor={Runpeng Wang, Ruibin Wang, Xinhai Zhao, Wenming Yang}}

\date{}
\hypersetup{
  pdftitle={VDSG: Towards Comprehensive Dense Video Caption Evaluation for Vision-Language Models via Video Directed Scene Graphs},
  pdfsubject={Dense video caption evaluation with Video Directed Scene Graphs},
  pdfkeywords={video captioning, evaluation, vision-language models, scene graphs, VDSG}
}
\begin{document}
\maketitle
\begin{abstract}
Driven by recent advances in VLMs, dense video captions have evolved to be significantly more detailed, extending beyond salient visual entities to describe complex spatio-temporal interactions and associations. However, most existing caption metrics rely heavily on text similarity or matching of decomposed semantic units, which fall short of capturing these intricate relational dynamics and leave the spatio-temporal relationships insufficiently evaluated. To explicitly benchmark the relational reasoning of VLMs, we propose leveraging Video Directed Scene Graphs (VDSGs) for caption evaluation. By modeling salient entities as nodes and their spatio-temporal interactions as directed edges, VDSGs convert implicit semantics into explicit, structural and verifiable graphs. Grounded in VDSGs, our proposed VDSGScore computes separate node- and edge-matching metrics, explicitly targeting factual content and relational fidelity, respectively. Furthermore, we introduce VDSG-Bench, a diverse multi-domain benchmark featuring human-verified VDSG ground-truth annotations across nine domains. Extensive evaluations on VDSG-Bench across state-of-the-art open- and closed-source VLMs validate that VDSGScore achieves superior alignment with human judgment, while also uncovering pervasive limitations in current VLMs regarding relational modeling---offering key insights for future model improvement.
\end{abstract}

\section{Introduction}

Dense video captioning (DVC) requires vision-language models (VLMs) to translate evolving visual streams into detailed and faithful textual descriptions \citep{krishna2017dense,wang2024tarsier}. With recent advances in VLMs, modern DVC has progressed toward finer granularity, demanding models to faithfully capture complex entity interactions and spatio-temporal dynamics over time~\citep{wang2024tarsier,chai2025auroracap,kong2025tuna,chu2025consolidation}. Reliable evaluation of DVC quality is therefore essential for revealing model capabilities and guiding further improvements.

However, existing captioning metrics fail to effectively evaluate modern VLM-generated DVCs. Current evaluation paradigms can be broadly categorized into three types:
(a) Lexical and Semantic Similarity Metrics (e.g., BLEU, CIDEr)~\citep{papineni2002bleu,vedantam2015cider}: While computationally efficient, they struggle with linguistic variation~\citep{anderson2016spice} and completely ignore underlying structural semantics.
(b) Holistic Model-Based LLM/VLM Judging~\citep{tong2025gveval,wei2025longcaptioning}: Although these methods better accommodate diverse language expressions, they operate as black boxes, offering limited interpretability and coarse-grained feedback.
(c) Fine-Grained Decomposition Methods (e.g., QA, keypoints, claims):
Many recent video-caption benchmarks adopt decomposition-based
evaluation, using explicit semantic units or targeted questions to
assess caption quality~\citep{wang2024tarsier,chai2025auroracap,
yu2025mctsvcb,gao2026cure}. These approaches excel at localizing
factual omissions and errors, yet their scoring units are typically
assessed separately or aligned as event
sequences~\citep{fujita2020soda,kong2025tuna,rawal2025argus}. Consequently, these paradigms provide limited support for jointly
verifying whether recognized visual facts are correctly associated
with entities and organized through faithful cross-event relations
(Table~\ref{tab:benchmark_comparison}).

Structured representations, particularly directed graphs, naturally address this limitation. By leveraging directed edges to connect isolated visual entities, they eliminate ``visual islands'' and provide a unified framework to explicitly model various relations~\citep{lu2025comprecap}. In image caption evaluation, directed graphs have been successfully adopted to model and verify relations including spatial relation and action relation~\citep{anderson2016spice,lu2025comprecap}. In video understanding, directed region links and evolving human--object
relations support action recognition and dynamic scene graph
prediction~\citep{wang2018spacetime,ji2020actiongenome,cong2021sttran}. However, video caption evaluation demands simultaneously addressing three core challenges: maintaining consistent entity identities and associating actions and conditions with the correct entities over time~\citep{sadhu2021visual,chen2026capricorn}, capturing temporal interactions across multiple events \citep{sadhu2021visual,fujita2020soda,kong2025tuna} and handling activity descriptions at varying granularities \citep{krishna2017dense,kong2025tuna}. As summarized in Table~\ref{tab:benchmark_comparison}, existing video-caption evaluators address some of these aspects individually \citep{wang2024tarsier,chai2025auroracap,rawal2025argus,kong2025tuna,gao2026cure,chen2026capricorn}, but do not jointly evaluate them within a unified directed structure.

To directly address the challenges of persistent entities over time, temporal interactions across events, and multi-granularity activity descriptions, VDSGs incorporate three core design mechanisms:
(1) \textbf{Temporally Grounded Content Representation}: VDSGs distinguish Object, Event, and State nodes to represent visible entities, localized actions, and time-varying object conditions, respectively. Events reference their participating objects, while states are bound to the objects they describe, preserving consistent entity identities and making their associations explicit over time.
(2) \textbf{Cross-Event Interaction Dynamics}: VDSGs connect these nodes through five types of directed edges: Action and Spatial edges capture object interactions and spatial relations, while Temporal, Causal, and Change edges represent temporal relations, causal dependencies, and object-state transitions, respectively. Together, these relations make both local interactions and cross-event dynamics explicit and verifiable.
(3) \textbf{Granularity-Aware Evaluation:} Grounded in VDSGs, we further design VDSGScore, a novel metric that computes decoupled node- and edge-matching scores to assess factual content and relational fidelity. Crucially, it innovatively handles variations in descriptive detail, ensuring consistent evaluation across macro-events and fine-grained sub-events.

We further construct \textbf{VDSG-Bench}, a diagnostic benchmark comprising 500 curated videos across nine domains with diverse temporal and relational structures. Each video is paired with a reliable reference VDSG, constructed via model-assisted drafting, element-level human verification, and deterministic structural validation. VDSG-Bench provides precise structural ground truth to evaluate both the factual correctness and relational organization of dense captions.

Experimentally, we rigorously validate \textbf{VDSGScore} through human evaluations and controlled structural perturbations, demonstrating superior agreement with human judgments and exceptional sensitivity to structural errors. Leveraging \textbf{VDSGScore} on \textbf{VDSG-Bench}, our evaluation of ten modern VLMs reveals a persistent gap: while models reliably recover salient factual content, they struggle to preserve the directed relations that organize those facts over time. Together, VDSGScore and VDSG-Bench provide a reliable, interpretable tool for benchmarking models and diagnosing structural caption failures.

Our work makes four key contributions: (1) we formulate VDSG, a temporally grounded directed representation that makes the relational structure of dense video captions explicit and verifiable; (2) we introduce VDSGScore, a structure-aware metric for evaluating agreement between caption-derived and human-verified VDSGs; (3) we construct VDSG-Bench, a 500-video diagnostic benchmark with diverse content and quality-controlled reference graphs; and (4) we demonstrate the reliability and diagnostic sensitivity of VDSGScore and reveal a persistent gap between factual content recovery and directed-relation fidelity in current models.

\begin{table*}[t]
\caption{Decomposition-based caption evaluation frameworks
compared across the three challenges.}
\label{tab:benchmark_comparison}
\centering
\normalsize
\setlength{\tabcolsep}{1.5pt}
\renewcommand{\arraystretch}{1.0}
\begin{tabular*}{0.97\textwidth}{@{\extracolsep{\fill}}l l c c c c c@{}}
\toprule
& & \multicolumn{2}{c}{Entity association}
  & \multicolumn{2}{c}{Cross-event relations}
  & Granularity \\
\cmidrule(lr){3-4}
\cmidrule(lr){5-6}
\cmidrule(l){7-7}
Framework & Unit
  & \shortstack{Persistent\\identity}
  & \shortstack{Entity\\binding}
  & \shortstack{Temporal\\order}
  & \shortstack{Causal / state\\dynamics}
  & Adaptation \\
\midrule
DREAM-1K~\citep{wang2024tarsier}
  & Event & -- & \vdsgPartial & \vdsgPartial & -- & -- \\
VDC~\citep{chai2025auroracap}
  & QA & -- & \vdsgPartial & \vdsgPartial & -- & -- \\
CaReBench~\citep{xu2026carebench}
  & Obj./Evt. & -- & \vdsgPartial & \vdsgPartial & -- & -- \\
VidCapBench~\citep{chen2025vidcapbench}
  & QA & -- & \vdsgPartial & \vdsgPartial & -- & -- \\
CAPability$^{\mathrm{I/V}}$~\citep{liu2025capability}
  & Element & -- & \vdsgPartial & \vdsgPartial & -- & -- \\
VCapsBench~\citep{zhang2026vcapsbench}
  & QA & -- & \vdsgPartial & \vdsgPartial & -- & -- \\
MCTS-VCB~\citep{yu2025mctsvcb}
  & Keypoint & -- & \vdsgPartial & \vdsgPartial & -- & -- \\
CapQuiz~\citep{wang2026capquiz}
  & MCQ & -- & \vdsgPartial & \vdsgPartial & -- & -- \\
VidCapQA~\citep{lin2026codeccap}
  & MCQ & \vdsgPartial & \vdsgPartial & \vdsgPartial & \vdsgPartial & -- \\
TUNA~\citep{kong2025tuna}
  & Event seq. & -- & \vdsgPartial & \yesmark & -- & \yesmark \\
ARGUS~\citep{rawal2025argus}
  & Sentence & -- & \vdsgPartial & \yesmark & -- & -- \\
CapRiCorn-1K~\citep{chen2026capricorn}
  & Keypoint & \yesmark & \vdsgPartial & \vdsgPartial & -- & -- \\
CompreCap$^{\mathrm{I}}$~\citep{lu2025comprecap}
  & DSG & n/a & \yesmark & n/a & n/a & n/a \\
\midrule
\textbf{VDSG (ours)}
  & \textbf{VDSG}
  & \yesmark & \yesmark & \yesmark & \yesmark & \yesmark \\
\bottomrule
\end{tabular*}
\par\vspace{3pt}
\parbox{0.97\textwidth}{\normalsize
\yesmark: explicit mechanism;
\vdsgPartial: semantic or QA-based assessment;
--: no dedicated mechanism; n/a: not applicable.
Binding: action/state--entity associations.
Dynamics: causality and state transitions.
I/V: image/video.}
\end{table*}

\section{Related Work}

\subsection{Dense and Detailed Video Captioning}

Dense video captioning was originally formulated as the joint
localization and description of multiple events in untrimmed
videos~\citep{krishna2017dense}. Early work focused on temporally
grounded event proposals and concise event-level captions~\citep{zhou2018masked}, while later
methods improved temporal localization and sequence
generation~\citep{wang2021pdvc,yang2023vid2seq}. With the emergence of
vision-language models, the task has expanded toward detailed,
open-ended accounts of entire videos, including paragraph-level,
timestamped, and hierarchical
descriptions~\citep{wang2024tarsier,chai2025auroracap,
wei2025longcaptioning,maaz2024videochatgpt}.

This evolution requires evaluators to accommodate variation in wording,
format, and event granularity while assessing whether salient content
is faithfully organized over time. Recent benchmarks have begun to
probe individual dimensions such as event order and subject
consistency~\citep{rawal2025argus,kong2025tuna,
chen2026capricorn}, but evaluating the broader temporal and relational
structure of dense captions remains an open problem.

\subsection{Video Caption Evaluation}

Video-caption evaluation has progressed through similarity-based
metrics, holistic model-based judging, and decomposition-based
evaluation.

\paragraph{Similarity-based evaluation.}
Similarity-based metrics compare generated captions with textual
references or visual features using lexical, semantic, or temporally
aligned similarity~\citep{papineni2002bleu,banerjee2005meteor,
vedantam2015cider,lin2004rouge,hessel2021clipscore,shi2022emscore,
liu2023factvc,fujita2020soda}. Although efficient and reproducible,
their aggregate scores can be sensitive to wording and granularity
and may obscure localized errors in long descriptions.

\paragraph{Holistic model-based judging.}
Model-based judges better accommodate open-ended language and
multidimensional criteria~\citep{tong2025gveval,
wei2025longcaptioning}. However, whole-caption judgments may entangle
factuality, completeness, fluency, and descriptiveness, while depending
on the judge model and evaluation protocol.

\paragraph{Decomposition-based evaluation.}
Decomposition-based methods improve factual localization by evaluating
questions, keypoints, claims, sentences, or events
separately~\citep{wang2024tarsier,chai2025auroracap,
chen2025vidcapbench,liu2025capability,xu2026carebench,
yu2025mctsvcb,zhang2026vcapsbench,gao2026cure}. Caption-then-QA
methods further assess whether captions preserve evidence needed for
downstream questions~\citep{wang2026capquiz,lin2026codeccap}, while
recent approaches incorporate event order, event sequences, or subject
consistency~\citep{rawal2025argus,kong2025tuna,
chen2026capricorn}. Nevertheless, their intermediate representations
are typically sets, hierarchies, or linear sequences of semantic
units, providing limited joint assessment of entity--relation
associations, relation direction, and dependencies across events. As
summarized in Table~\ref{tab:benchmark_comparison}, the relational
organization of dense captions remains only partially evaluated.

\subsection{Graph-Based Caption Evaluation}

Graph-based representations preserve relational information that is
lost when semantic elements are evaluated independently. In image
caption evaluation, scene-graph-based metrics explicitly represent
objects, attributes, and relations, supporting the assessment of
factual and relational content~\citep{anderson2016spice,
dong2024capture,lu2025comprecap}. For video understanding, prior graph
representations connect regions across frames, model evolving object
relations, or link events and their participants across fixed temporal
segments~\citep{wang2018spacetime,ji2020actiongenome,cong2021sttran,
sadhu2021visual}.

However, image scene graphs primarily describe static configurations~\citep{johnson2015scenegraphs},
leaving persistent entity identities, temporally grounded events, and
cross-event dependencies outside their scope. Prior video graphs are designed for specific tasks such as action
recognition and dynamic scene graph prediction~\citep{wang2018spacetime,ji2020actiongenome,cong2021sttran,kim2025nlvsgg}. Their scope does not
extend to aligning activity descriptions at different levels of detail
or comparing the temporal relations among the events described. Existing video-caption evaluators model
some of these aspects individually~\citep{rawal2025argus,kong2025tuna,chen2026capricorn}, with
limited support for jointly verifying entity bindings and cross-event
relations when descriptions differ in granularity. VDSG addresses this gap by jointly representing temporally
grounded content and its directed dependencies. VDSGScore separately
evaluates factual and relational fidelity while accommodating
variation in event granularity.

\section{VDSG Formulation and Evaluation}
\label{sec:vdsg}

\begin{figure*}[t]
\centering
\includegraphics[width=\textwidth]{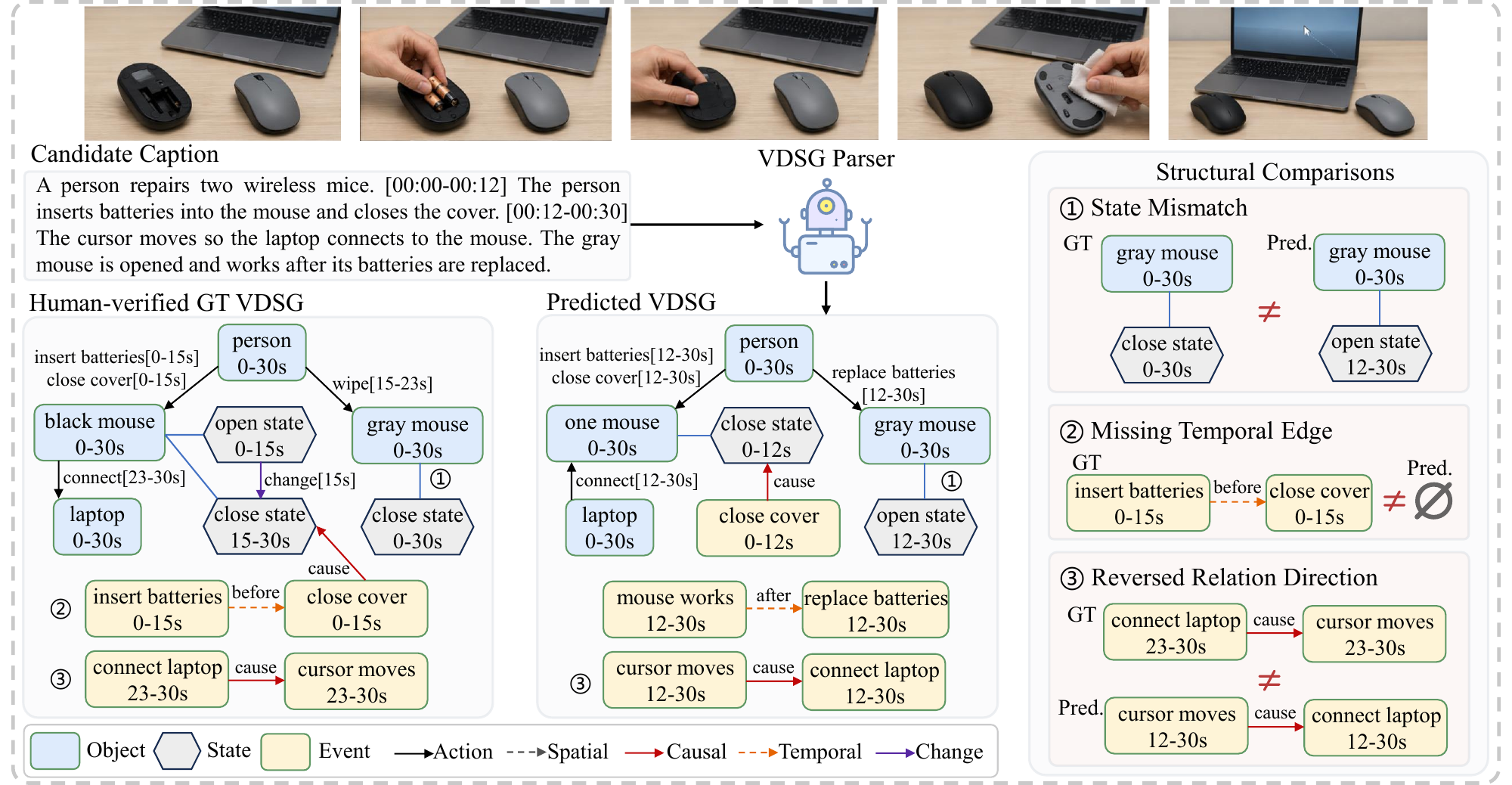}
\caption{Overview and illustrative case of VDSG-based caption
evaluation.  A candidate caption is parsed into a predicted VDSG and
compared with the human-verified ground-truth VDSG.  Temporally
grounded Object, Event, and State nodes together with typed directed
relations expose state, temporal, and endpoint-direction
discrepancies, which are summarized by VDSGScore.}
\label{fig:vdsg_eval}
\end{figure*}

VDSGs make persistent entity associations and cross-event dependencies
explicit; VDSGScore evaluates these structures across descriptive
granularities. Given a candidate caption \(\hat C\), a shared
schema-constrained parser \(\mathcal P\) constructs
\(\hat G=\mathcal P(\hat C)\). VDSGScore compares \(\hat G\) with a
human-verified reference graph \(G^*\), separately measuring factual
content and relational fidelity (Fig.~\ref{fig:vdsg_eval}).

\subsection{Temporally Grounded Content Representation}
\label{sec:vdsg_representation}

To preserve entity identity and associate actions and conditions with
the correct entities over time, we represent a description as a typed
directed graph
\begin{equation}
G=(V,E),\qquad V=V^o\cup V^e\cup V^s,
\label{eq:vdsg}
\end{equation}
where \(V^o,V^e,V^s\) denote Object, Event, and State nodes. Each node
has a temporal interval \(I_v\) delimiting its presence or validity.

\textbf{Object nodes} represent distinct visible entities through their
categories, names, and attributes; repeated mentions share one node
across time. \textbf{Event nodes} describe localized actions and their
locations, with participant sets \(P(e)\subseteq V^o\) linking actions
to the Objects involved. \textbf{State nodes} describe time-varying
conditions, each bound to an Object through \(b(s)\in V^o\).
These shared Object references preserve entity identity across actions
and changing conditions. For example, a mouse retains one Object node
as its cover closes, while separate States record the open and closed
conditions and their temporal scopes.

\subsection{Cross-Event Interaction Dynamics}
\label{sec:vdsg_relations}

To capture interactions and dependencies across events, VDSGs connect
temporally grounded nodes through five relation types:
\begin{equation}
E=E^a\cup E^p\cup E^t\cup E^c\cup E^\Delta,
\label{eq:vdsg_relations}
\end{equation}
\textbf{Action} and \textbf{Spatial} edges connect Objects, encoding
agent--patient roles and relative positions, respectively. Their
temporal intervals localize these interactions within the video.
\textbf{Temporal} edges connect Events through relations such as
\textit{before}, \textit{after}, and \textit{overlaps}.
\textbf{Causal} edges link an Event to an Event or State that it causes,
enables, or prevents. \textbf{Change} edges connect successive States
of the same Object, making its evolution explicit.

For example, a Temporal edge orders battery insertion before mouse-cover
closure, while a Change edge links the mouse's open and closed States.
These directed relations distinguish captions that mention the same
entities and actions but assign different roles, event orders, or
consequences.

\subsection{Granularity-Aware Evaluation with VDSGScore}
\label{sec:vdsgscore}

The same activity may be described as one macro-event or several finer
events. VDSGScore accommodates this variation through entity-aware node
alignment, many-to-many event coverage, and directed relation
verification.

\paragraph{Entity-aware content alignment.}
We first align Objects by maximum-weight bipartite matching, discarding
pairs below the Object threshold. Compatibility \(q_o\in[0,1]\)
combines label, attribute, and temporal agreement. These correspondences
anchor event participants, state bindings, and relation endpoints.
States are aligned analogously using compatibility \(q_s\), which
combines condition similarity, bound-Object agreement, and temporal
compatibility. For \(x\in\{o,s\}\), the retained matches
\(\mathcal M_x\) yield soft precision and recall:
\begin{equation}
\begin{gathered}
P_x=\frac{\sum_{(i,j)\in\mathcal M_x}q_x(\hat v_i,v_j^*)}{|\hat V^x|},
\\
R_x=\frac{\sum_{(i,j)\in\mathcal M_x}q_x(\hat v_i,v_j^*)}{|V^{x*}|}.
\end{gathered}
\label{eq:soft_pr}
\end{equation}
Their harmonic mean gives \(F_x\), accounting for both unsupported
predictions and omitted reference content.

\paragraph{Granularity-aware event coverage.}
Event compatibility \(q_{ij}=q_e(\hat e_i,e_j^*)\) combines description
similarity, participant agreement under Object alignment, temporal
compatibility, and location similarity. Eligible pairs satisfy
\begin{equation}
\mathcal A_e(\theta)=
\{(i,j):q_{ij}\geq\theta,\ q_{\mathrm{time}}(\hat e_i,e_j^*)>0\}.
\label{eq:event_candidates}
\end{equation}
Let \(J_{ij}^{\mathrm p}\subseteq\hat I_i\) and
\(J_{ij}^{\mathrm r}\subseteq I_j^*\) denote supported intervals on
the prediction and reference sides. They result from interval intersection
with coarse-timestamp normalization, which extends support to the base interval for
containment involving a coarse span or overlap between two coarse
spans.
Prediction-side support is
\begin{equation}
\begin{aligned}
c_i^{\mathrm p}={}&\frac{1}{|\hat I_i|}\int_{\hat I_i}\max\Bigl(
\{q_{ij}:(i,j)\in\mathcal A_e(\theta_e),\,\\
&\hspace{26mm}t\in J_{ij}^{\mathrm p}\}\cup\{0\}\Bigr)\,dt,
\end{aligned}
\label{eq:event_support}
\end{equation}
with \(c_j^{\mathrm r}\) defined analogously on the reference side.
The pointwise maximum lets compatible sub-events jointly support a
macro-event, counting overlapping support once within each base event. Averaging over
events gives
\begin{equation}
\begin{gathered}
P_e^{\mathrm{cov}}=\frac{1}{|\hat V^e|}\sum_i c_i^{\mathrm p},
\\
R_e^{\mathrm{cov}}=\frac{1}{|V^{e*}|}\sum_j c_j^{\mathrm r},
\end{gathered}
\label{eq:event_coverage}
\end{equation}
whose harmonic mean is \(F_e^{\mathrm{cov}}\).

\paragraph{Directed relation verification.}
Each edge type is evaluated using the Object and State mappings and
\(\mathcal A_e(\theta_{\mathrm{map}})\), which retains multiple Event
correspondences to carry granularity-aware alignment into relation
evaluation. Edge pairs require corresponding source and target nodes
in the specified direction; compatibility combines predicate, endpoint,
and available temporal agreement. Same-type bipartite matching yields
soft precision, recall, and F-scores as in Eq.~\ref{eq:soft_pr}.
Symmetric Spatial predicates such as \textit{near} also permit reversed
endpoints. Temporal evaluation combines explicit-edge agreement with
event-order consistency derived from aligned intervals.

\paragraph{Separate content and relation scores.}
Object scoring combines match, attribute, and temporal scores; Event
combines coverage, participant, and temporal scores; and State combines
match and temporal scores. Node and Edge scores aggregate the three
node components and five relation components, respectively:
\begin{equation}
\begin{gathered}
\mathcal S(\mathcal I)=
\frac{\sum_{k\in\mathcal I}w_k s_k}{\sum_{k\in\mathcal I}w_k},\\
\mathrm{VDSGScore}=0.60S_{\mathrm{node}}+0.40S_{\mathrm{edge}},
\end{gathered}
\label{eq:aggregation}
\end{equation}
Here, \(\mathcal I\) includes types present in either graph; a type
present in only one graph scores zero. All models use the same default
weights (supplementary material, Sec.~\ref{app:sec:score}), and
dataset scores are macro-averaged over videos. Separate Node and Edge
scores distinguish content recovery from relational fidelity, while
type-wise precision and recall localize omissions and incorrect entity
associations or relations.

\section{VDSG-Bench}
\label{sec:vdsg_bench}

VDSG-Bench is a diagnostic benchmark of 500 multi-event videos spanning
20--300 seconds and nine categories, each with a human-verified reference
VDSG. Its 24,375 nodes
and 30,805 directed edges combine explicit entity bindings, cross-event
relations, and localized Events to support evaluation of the three
challenges in Section~\ref{sec:vdsg}.

\begin{figure*}[t]
\centering
\includegraphics[width=\textwidth]{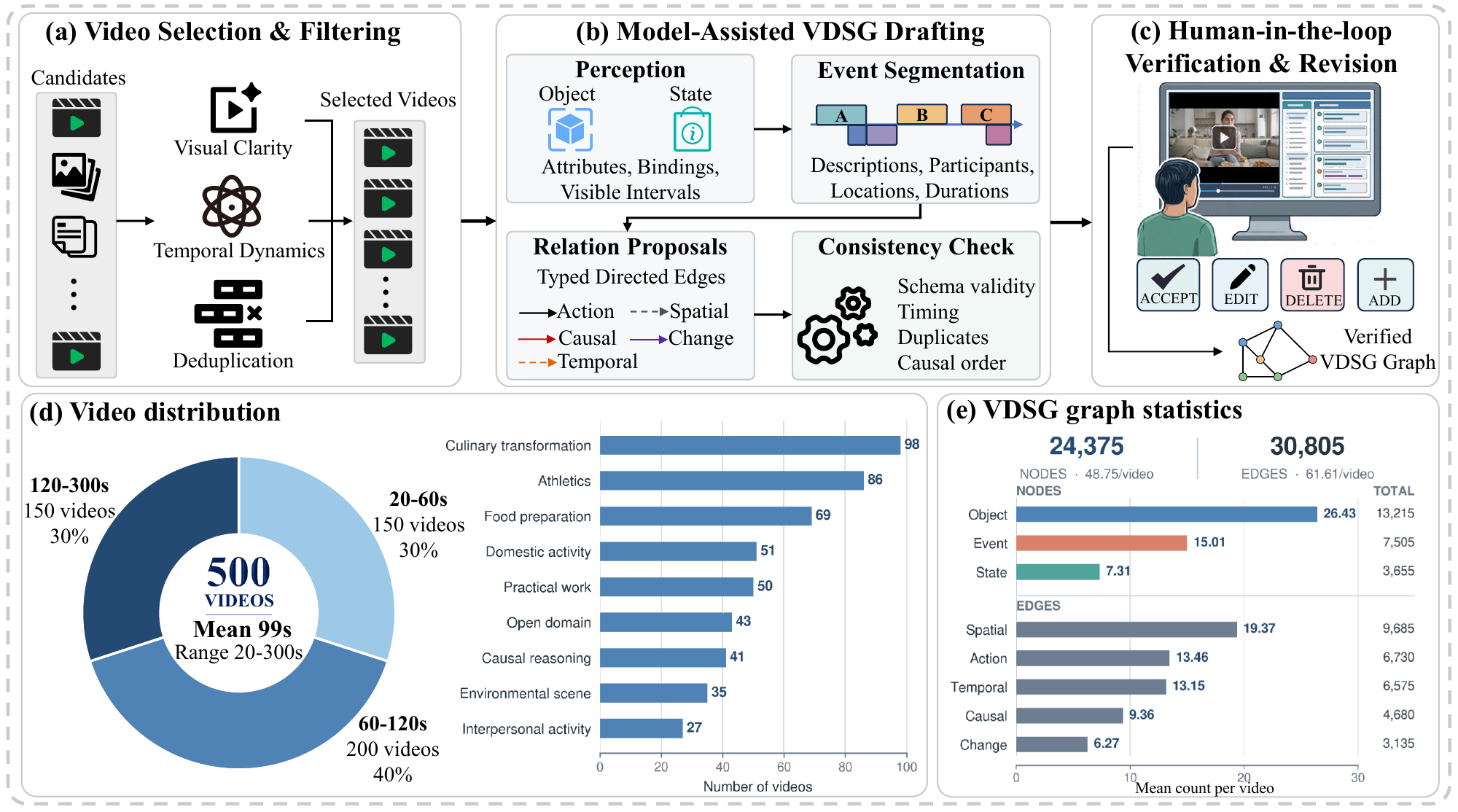}
\caption{VDSG-Bench construction and composition. Model-assisted drafting and
human verification yield reference VDSGs for 500 diverse multi-event videos.}
\label{fig:bench_overview}
\end{figure*}

\subsection{Benchmark Scope and Video Selection}
\label{sec:bench_selection}

We draw videos from six public resources:
ActivityNet/Video-ChatGPT~\citep{krishna2017dense,maaz2024videochatgpt},
YouCook2~\citep{zhou2018youcook2},
CaReBench~\citep{xu2026carebench},
Charades~\citep{sigurdsson2016charades},
Open-Sora/Pexels~\citep{lin2024opensora}, and
Video-MME-v2~\citep{fu2026videommev2}.
Screening checks availability, decodability, visual clarity, and temporal
dynamics, removing static or uninformative clips. Uniformly sampled
visual features retrieve potential near-duplicates for manual review.

Selection balances video duration, category, and structural coverage of
interactions, temporal development, causality, and state changes.
These activities require consistent entity associations through changing
conditions, connect events with their consequences, and support
descriptions of both overall activities and constituent actions.

\subsection{Human-in-the-Loop VDSG Annotation}
\label{sec:bench_annotation}

Model-assisted drafting produces Object and State nodes, temporally
segmented Events, and typed directed edges, followed by checks of
schema validity, timing, duplicates, causal order, and state transitions
(Fig.~\ref{fig:bench_overview}). Annotators inspect the original video
and \emph{accept}, \emph{edit}, \emph{delete}, or \emph{add} graph
elements. They verify node existence, event boundaries, participant and
state bindings, and each relation's type, endpoints, and direction.
Ambiguities undergo additional review and adjudication; element-level
revision logs preserve traceability.

\paragraph{Annotation scope.}
Annotations cover salient, observable Objects, Events, and States.
Stable properties are Object attributes; time-varying conditions are
States. Causal and Change edges require visual support, and Temporal
edges capture meaningful cross-event structure.

\subsection{Quality Assurance}
\label{sec:bench_quality}

A deterministic validator checks unique identifiers, references,
endpoint types, temporal intervals, self-relations, and Change
consistency in every revised graph. Independent schema-aware review of
a stratified 50-video subset yields agreement of 0.92 for typed node
identity and content, and 0.81 for relation type, endpoints, and
direction.

\subsection{Benchmark Statistics}
\label{sec:bench_statistics}

The benchmark contains 13.8 hours of video with a 30\%--40\%--30\%
short/medium/long allocation. A video has a median of 45 nodes and 58
directed edges.

\paragraph{Entity associations over time.}
Each video averages 26.43 Objects, 15.01 Events, and 7.31 States.
Shared Object references link event participants and time-varying
States, providing explicit ground truth for which entities act and
whose conditions change.

\paragraph{Cross-event interactions.}
Temporal, Causal, and Change edges contribute 14,390 relations
(46.7\% of all edges), providing explicit references for event order,
causal dependencies, and object-state evolution.

\paragraph{Activity granularity.}
Videos contain 4--54 annotated Events, with a median of 14. Their
localized spans support coverage-based comparison of coarse activity
summaries and fine-grained action descriptions
(Section~\ref{sec:vdsgscore}).

Each item retains its source identifier, video metadata, category and
duration labels, reference VDSG, caption, and validation record for
auditing. The release will include the schema, prompts, quality-control
rules, and evaluation code; source videos remain under their original
licenses.

\section{Experiments}
\label{sec:experiments}

\subsection{Experimental Setup}
\label{sec:exp_setup}

We evaluate 10 captioning models in 11 configurations on 500
VDSG-Bench videos (Table~\ref{tab:main_results})~\citep{openai2026gpt55,
openai2026gpt54mini,google2026gemini31pro,google2026gemini31flashlite,
yang2025qwen3,hong2025glm46v,meta2025llama4,chen2024sharegpt4video,
yang2023vid2seq,wang2021pdvc}. VDSGScore uses the
same caption-only GPT-5.5 parser and scoring profile for all outputs
and macro-averages scores over videos. AutoDQ, VDCScore, and G-VEval
also use GPT-5.5 in their official evaluation templates. The full
comparison covers lexical, event-alignment, decomposed, and holistic
metrics (Table~\ref{tab:human_alignment}).

\begin{table}[t]
\caption{Agreement with video-grounded human judgments on VDSG-Bench. The Default and Qwen variants of VDSGScore use GPT-5.5
and Qwen-3.8-27B as parsers, respectively. Within $\tau_b$ denotes
the mean within-video Kendall correlation.}
\label{tab:human_alignment}
\centering
\small
\setlength{\tabcolsep}{3pt}
\begin{tabular*}{\columnwidth}{@{\extracolsep{\fill}}lccc@{}}
\toprule
Metric & Caption $\rho$ & Within $\tau_b$ & Model $\rho$ \\
\midrule
BLEU-4   & 0.471 & 0.419 & 0.873 \\
METEOR   & 0.425 & 0.423 & 0.782 \\
ROUGE-L  & 0.541 & 0.423 & 0.845 \\
CIDEr    & 0.544 & 0.529 & 0.927 \\
SODA-F1  & 0.613 & 0.510 & 0.736 \\
FactVC   & 0.520 & 0.445 & 0.527 \\
EMScore  & 0.485 & 0.349 & 0.682 \\
AutoDQ   & 0.573 & 0.437 & 0.864 \\
VDCScore & 0.653 & 0.549 & \textbf{0.945} \\
G-VEval  & 0.697 & 0.614 & 0.927 \\
\addlinespace[2pt]
\textbf{VDSGScore (Default)}
         & \textbf{0.857} & \textbf{0.669} & \textbf{0.945} \\
VDSGScore (Qwen)
         & 0.763 & 0.627 & 0.936 \\
\bottomrule
\end{tabular*}
\end{table}

Three annotators independently rate each caption on a five-point
semantic fidelity scale, seeing only its source video and anonymized
text. We compare scores with the aggregated ratings using caption-level
Spearman \(\rho\), mean within-video Kendall \(\tau_b\), and Spearman
\(\rho\) between configuration-level means. Confidence intervals use
2,000 video-cluster bootstrap samples. Model and baseline settings
and the rating rubric are in the supplementary material
(Secs.~\ref{app:sec:repro}--\ref{app:sec:human}).

\subsection{Human Alignment and Robustness}
\label{sec:human_alignment}

\paragraph{Alignment with human judgments.}
VDSGScore aligns most closely with independent human ratings at the
caption level (\(\rho=0.857\), 95\% CI \([0.832,0.877]\)), leading
G-VEval, the strongest baseline, by \(0.160\)
(Table~\ref{tab:human_alignment}). Its within-video advantage
(\(\tau_b=0.669\) vs.\ \(0.614\)) shows that it better distinguishes
caption fidelity given the same visual evidence. At the model level,
VDSGScore and VDCScore share the highest Spearman correlation with
human ratings (\(\rho=0.945\)).

\begin{table}[t]
\centering
\caption{Agreement with human-parsed VDSGs, measured by mean
VDSGScore over 50 randomly sampled captions per source.}
\label{tab:parser_fidelity}
\small
\begin{tabular*}{\columnwidth}{@{\extracolsep{\fill}}lccc@{}}
\toprule
Caption source & Overall & Node & Edge \\
\midrule
GPT-5.5          & 0.900 & 0.941 & 0.839 \\
Qwen-3.6-35B-A3B & 0.903 & 0.946 & 0.839 \\
ShareGPT4V      & 0.854 & 0.906 & 0.776 \\
\bottomrule
\end{tabular*}
\end{table}

\paragraph{Parser fidelity.}
On 150 captions from three model families, the default parser and
human annotators build VDSGs from the same text. Agreement ranges
from \(0.854\) to \(0.903\) Overall and \(0.776\) to \(0.839\)
on Edge, supporting the extraction of both content and relations
from model-generated captions (Table~\ref{tab:parser_fidelity}).
A complementary round trip measures how closely the parser recovers
the source VDSGs from their human-checked, graph-derived reference
captions. Scores of \(0.986\) Overall, \(0.993\) on Node, and
\(0.976\) on Edge show recovery of both annotated content and
directed relations.
The supplementary material (Secs.~\ref{app:sec:parser_gt}--\ref{app:sec:parser_human})
details both protocols.

\paragraph{Parser replacement.}
The human-alignment advantage carries over to a second parsing
backbone. With Qwen-3.8-27B in place of GPT-5.5 and the graph schema
and scoring profile fixed, VDSGScore still leads G-VEval at the caption
level (\(\rho=0.763\), a lead of \(0.066\)) and within videos
(\(\tau_b=0.627\) vs.\ \(0.614\))
(Table~\ref{tab:human_alignment}).

\paragraph{Weight sensitivity.}
\label{sec:weight_sensitivity}
Human alignment remains stable across 67 one-factor perturbations
spanning all 12 matching and aggregation weight groups. Each
variant adjusts one weight by up to \(0.10\) and renormalizes
its group. With the parsed graphs and ratings fixed on 80 videos
(880 captions), caption-level \(\rho\) stays within \([0.848,0.860]\),
at most \(0.010\) from the default on the same subset. Within-video
mean \(\tau_b\) and model-level \(\rho\) range over
\([0.657,0.677]\) and \([0.936,0.973]\), respectively.

\subsection{Sensitivity to Structural Errors}
\label{sec:controlled_perturbations}

\begin{figure*}[t]
\centering
\includegraphics[width=\textwidth]{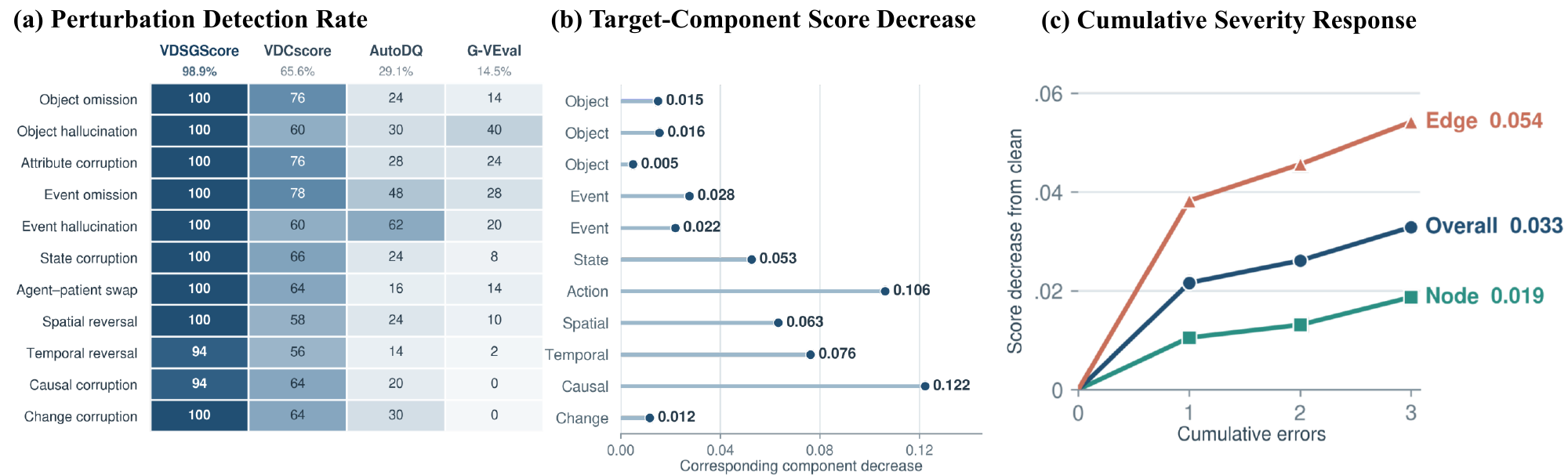}
\caption{Controlled-error evaluation. Detection indicates a score decrease from
the clean caption. Target-component decreases average 50 examples per
operator; severity curves average 50 cumulative-error chains.}
\label{fig:perturbation_analysis}
\end{figure*}

% Place the benchmark table near the start of its discussion in two columns.
\begin{table*}[!t]
\caption{VDSGScore means over 500 videos. Best/second-best values are bold/underlined; $\dagger$ denotes Qwen without thinking.}
\label{tab:main_results}
\centering
\small
\setlength{\tabcolsep}{3pt}
\renewcommand{\arraystretch}{1.04}
\begin{tabular*}{\textwidth}{@{\extracolsep{\fill}}lccccccccccc@{}}
\toprule
Model & Overall & Node & Edge & Obj. & Event & State &
Action & Spatial & Temp. & Causal & Change \\
\midrule
\multicolumn{12}{@{}l}{\itshape Proprietary general-purpose models} \\
GPT-5.5
& \textbf{0.572} & \textbf{0.670} & \underline{0.426}
& \textbf{0.702} & 0.686 & \textbf{0.578}
& 0.326 & \textbf{0.362} & 0.499 & \underline{0.433}
& \textbf{0.548} \\
Gemini-3.1-Pro
& \underline{0.567} & \underline{0.650} & \textbf{0.443}
& 0.636 & \textbf{0.696} & \underline{0.571}
& \textbf{0.346} & 0.322 & \textbf{0.578} & \textbf{0.443}
& \underline{0.546} \\
GPT-5.4-mini
& 0.557 & 0.649 & 0.419
& \underline{0.668} & 0.675 & 0.558
& 0.306 & 0.328 & 0.541 & 0.410 & 0.539 \\
Gemini-3.1-Flash-Lite
& 0.542 & 0.629 & 0.410
& 0.593 & \underline{0.689} & 0.558
& 0.311 & 0.292 & 0.524 & 0.425 & 0.538 \\
\addlinespace[1pt]
\multicolumn{12}{@{}l}{\itshape Open-source general-purpose models} \\
Qwen-3.6-35B-A3B
& 0.539 & 0.622 & 0.415
& 0.623 & 0.662 & 0.531
& \underline{0.328} & 0.315 & \underline{0.544} & 0.369 & 0.527 \\
GLM-4.6V-FP8
& 0.539 & 0.633 & 0.398
& 0.660 & 0.660 & 0.524
& 0.292 & \underline{0.340} & 0.513 & 0.353 & 0.510 \\
Qwen-3.6-35B-A3B\(^{\dagger}\)
& 0.529 & 0.618 & 0.395
& 0.644 & 0.642 & 0.515
& 0.307 & 0.322 & 0.508 & 0.323 & 0.527 \\
Llama-4-Scout
& 0.462 & 0.569 & 0.302
& 0.583 & 0.608 & 0.454
& 0.208 & 0.246 & 0.418 & 0.239 & 0.408 \\
\addlinespace[1pt]
\multicolumn{12}{@{}l}{\itshape Specialized dense-captioning models} \\
ShareGPT4V
& 0.478 & 0.589 & 0.312
& 0.636 & 0.610 & 0.458
& 0.225 & 0.287 & 0.413 & 0.235 & 0.403 \\
Vid2Seq
& 0.297 & 0.379 & 0.174
& 0.458 & 0.364 & 0.276
& 0.124 & 0.110 & 0.252 & 0.153 & 0.243 \\
PDVC
& 0.158 & 0.234 & 0.043
& 0.404 & 0.145 & 0.137
& 0.016 & 0.020 & 0.091 & 0.018 & 0.076 \\
\bottomrule
\end{tabular*}

\end{table*}

We isolate the effect of individual structural errors by applying 11
single-error operators to 50 reference captions. The resulting 550 edits
preserve unrelated content, and the same parser processes the clean and
edited captions. An edit counts as detected if it lowers the overall
score. VDSGScore detects \(544/550\) errors (98.9\%), \(33.3\) percentage
points above VDCScore, the strongest competing evaluator
(\(361/550\), 65.6\%) (Fig.~\ref{fig:perturbation_analysis}(a)).
Across five relation-focused operators, it detects \(244/250\) edits
(97.6\%), including every agent--patient swap, spatial reversal, and
state-change corruption. These results show that VDSGScore detects
errors in how content is linked even when the relevant entities,
events, and states are still mentioned.

The component scores help localize these errors. All 11 operators
lower their target component on average
(Fig.~\ref{fig:perturbation_analysis}(b)). An agent--patient swap,
for example, lowers Action by \(0.106\) on average while Object stays
at \(1.000\). The separate scores identify the role error while
preserving credit for the correctly mentioned entities.

VDSGScore also tracks error accumulation within a caption. In all 50
chains, Overall decreases monotonically as up to three non-overlapping
errors are added. The mean Overall drop grows from \(0.022\) for one
error to \(0.026\) for two and \(0.033\) for three, with larger drops
in Edge than in Node at each count
(Fig.~\ref{fig:perturbation_analysis}(c)). The supplementary material
(Sec.~\ref{app:sec:perturb}) lists the operators and per-operator results.

\subsection{Benchmark Results and Diagnosis}
\label{sec:benchmark_results}

\paragraph{Relational fidelity.}
Separate Node and Edge scores reveal a shared gap in linking
entities, events, and states. Edge scores are lower across all
11 configurations, with a mean of \(0.340\) compared with
\(0.567\) for Node (Table~\ref{tab:main_results}).
For each of the three caption sources in Table~\ref{tab:parser_fidelity},
the Node--Edge gap is larger when evaluating captions against video-grounded reference graphs on VDSG-Bench (\(0.207\)--\(0.277\) across sources)
than in agreement with human parses of the same sampled captions
(\(0.102\)--\(0.130\)), with the same parser in both settings.
Together with the \(0.976\) Edge score in the reference-caption
round trip, this pattern supports using the Node and Edge breakdown
to pinpoint relational weaknesses in generated captions.

\paragraph{Model-specific relation profiles.}
GPT-5.5 leads Overall (\(0.572\) vs.\ \(0.567\) for Gemini-3.1-Pro),
and Gemini-3.1-Pro leads Edge (\(0.443\) vs.\ \(0.426\)).
Component scores also distinguish models with similar Overall
scores. Qwen-3.6-35B-A3B and GLM-4.6V-FP8 both round to
\(0.539\) Overall, with stronger temporal ordering for Qwen
(\(0.544\) vs.\ \(0.513\)) and stronger spatial relations for GLM
(\(0.340\) vs.\ \(0.315\)).

\paragraph{Consistency across video categories.}
The aggregate ranking summarizes a consistent pattern across
content domains. Category-level rankings correlate with it at
\(\rho=0.818\)--\(0.988\). Among the 10 primary models,
GPT-5.5 leads six categories and Gemini-3.1-Pro leads three.

\section{Conclusion}

We introduced VDSG, VDSGScore, and VDSG-Bench as a unified framework for
structure-aware evaluation of dense video captions. VDSG makes persistent
entity associations and directed cross-event dependencies explicit and
verifiable. VDSGScore separately evaluates factual coverage and relational
fidelity across event granularities. VDSG-Bench provides human-verified
reference graphs for 500 videos spanning nine domains. VDSGScore achieves
a caption-level Spearman correlation of 0.857 with human judgments,
exceeding the strongest baseline by 0.160, and detects 98.9\% of controlled
structural errors. Evaluation of ten models reveals a consistent gap
between factual content recovery and directed-relation fidelity. By
exposing errors in how entities, actions, and states are connected over
time, our framework provides targeted diagnostics of relational fidelity.
Future work could use these diagnostics to guide dense video caption
generation and refinement.

\section*{LLM Usage Statement}
Generative models assisted with drafting reference VDSGs and generating
captions from the finalized graphs. Human annotators verified the graphs
and reference captions against the source videos. GPT-5.5 parses
candidate captions and serves as the backend for AutoDQ, VDCScore,
and G-VEval. Qwen-3.8-27B is evaluated as an alternative parser.
ChatGPT and Claude assisted with language editing and LaTeX preparation.

{\small
\setlength{\bibsep}{0.5pt}
\setlength{\baselineskip}{10pt}
\bibliographystyle{ieeenat_fullname}
\bibliography{reference0729}
}

\clearpage
\onecolumn
\appendix
\setcounter{table}{0}
\setcounter{figure}{0}
\setcounter{equation}{0}
\renewcommand{\thetable}{S\arabic{table}}
\renewcommand{\thefigure}{S\arabic{figure}}
\renewcommand{\theequation}{S\arabic{equation}}
% Distinct hyperlink destinations after resetting the appendix counters.
\renewcommand{\theHtable}{supp.\arabic{table}}
\renewcommand{\theHfigure}{supp.\arabic{figure}}
\renewcommand{\theHequation}{supp.\arabic{equation}}
\begin{center}\Large\bfseries Supplementary Material\end{center}
\vspace{0.5em}
\FloatBarrier
\section{Complete VDSG Schema}
\label{app:sec:schema}

A Video Directed Scene Graph is a typed, temporally grounded directed
graph
\begin{equation}
\begin{gathered}
G=(V,E),\quad V=V^o\cup V^e\cup V^s,\\
E=E^a\cup E^p\cup E^t\cup E^c\cup E^\Delta ,
\end{gathered}
\end{equation}
where \(V^o,V^e,V^s\) are Object, Event, and State nodes and
\(E^a,E^p,E^t,E^c,E^\Delta\) are Action, Spatial, Temporal, Causal,
and Change edges. Identifiers are local references within one graph;
predicted and reference identifiers are never compared directly.

\begin{table*}[!htbp]
\caption{VDSG node schema. Identifiers are local to each graph; time spans use two \texttt{HH:MM:SS} timestamps.}
\label{app:tab:node_schema}
\centering
\small
\setlength{\tabcolsep}{3.5pt}
\begin{tabular}{@{}p{0.12\linewidth}p{0.36\linewidth}p{0.46\linewidth}@{}}
\toprule
\raggedright Type & \raggedright Fields & \raggedright Meaning and constraints \tabularnewline
\midrule
\raggedright Object & \raggedright \texttt{id}, \texttt{category}, \texttt{name}, \texttt{attributes}, \texttt{time\_span} & \raggedright A persistent visible entity. Use the most specific category, a proper name or null, and observable non-relational attributes. Merge the same entity across time; retain distinct instances separately. On-screen text uses \texttt{text\_overlay}. \tabularnewline
\addlinespace
\raggedright Event & \raggedright \texttt{id}, \texttt{description}, \texttt{participants}, \texttt{time\_span}, \texttt{location} & \raggedright A temporally localized action or event. The description is a verb phrase; participants reference existing Objects; location is a place string or null. Candidate and reference events may differ in granularity. \tabularnewline
\addlinespace
\raggedright State & \raggedright \texttt{id}, \texttt{object\_id}, \texttt{state\_value}, \texttt{time\_span} & \raggedright A persistent condition or result bound to one existing Object. Stable visual properties are Object attributes rather than States. \tabularnewline
\bottomrule
\end{tabular}
\end{table*}

\begin{table*}[!htbp]
\caption{VDSG edge schema. Each edge has an identifier, type, source, target, and predicate; Action, Spatial, and Change also carry a time span.}
\label{app:tab:edge_schema}
\centering
\small
\setlength{\tabcolsep}{3.5pt}
\begin{tabular}{@{}p{0.12\linewidth}p{0.23\linewidth}p{0.59\linewidth}@{}}
\toprule
\raggedright Type & \raggedright Legal endpoints & \raggedright Meaning and constraints \tabularnewline
\midrule
\raggedright Action & \raggedright Object $\rightarrow$ Object & \raggedright Agent-to-patient interaction; source and target preserve semantic roles. \tabularnewline
\raggedright Spatial & \raggedright Object $\rightarrow$ Object & \raggedright Location of the source relative to the target. Direction is preserved except for symmetric predicates such as \emph{near}. \tabularnewline
\raggedright Temporal & \raggedright Event $\rightarrow$ Event & \raggedright Cross-event order or overlap, including \emph{before}, \emph{after}, \emph{during}, \emph{overlaps}, and \emph{meets}. Self-relations are invalid. \tabularnewline
\raggedright Causal & \raggedright Event $\rightarrow$ Event/State & \raggedright A cause or enabling event points to its consequence. Predicates include \emph{causes}, \emph{enables}, \emph{prevents}, and \emph{leads to}. \tabularnewline
\raggedright Change & \raggedright State $\rightarrow$ State & \raggedright An earlier state points to a later state of the same Object. The transition and its temporal scope must be visually supported. \tabularnewline
\bottomrule
\end{tabular}
\end{table*}

\paragraph{Annotation scope.}
Reference graphs retain salient, visually supported Objects, Events,
States, and relations. Incidental background content is omitted.
Causal and Change edges require visual support, while Temporal edges
capture meaningful cross-event organization rather than an exhaustive
all-pairs ordering.

\FloatBarrier
\section{Caption-to-VDSG Parser and Validation}
\label{app:sec:parser}

\subsection{Fixed parser configuration}

Table~\ref{app:tab:parser_config} gives the configuration shared
by every evaluated captioning system in the main benchmark. The parser
replacement experiment uses Qwen-3.8-27B with the same graph schema and
scoring profile.

\begin{table}[!htbp]
\caption{Default caption-to-VDSG parser configuration.}
\label{app:tab:parser_config}
\centering
\small
\setlength{\tabcolsep}{3.5pt}
\begin{tabular}{@{}p{0.32\columnwidth}p{\dimexpr0.68\columnwidth-2\tabcolsep\relax}@{}}
\toprule
\raggedright Item & \raggedright Configuration \tabularnewline
\midrule
\raggedright Parser model & \raggedright \texttt{gpt-5.5}, API \tabularnewline
\raggedright Temperature / seed & \raggedright $0.0$ / seed not configured \tabularnewline
\raggedright Output limit & \raggedright API default; no \texttt{max\_tokens} field is sent \tabularnewline
\raggedright Input & \raggedright Candidate caption \tabularnewline
\raggedright Output & \raggedright Strict JSON using Tables~\ref{app:tab:node_schema} and~\ref{app:tab:edge_schema} \tabularnewline
\raggedright Cross-system control & \raggedright Shared prompt, model, decoding, validation, and scoring profile \tabularnewline
\raggedright Alternative parser & \raggedright Qwen-3.8-27B; human-alignment results in Appendix~\ref{app:sec:human} \tabularnewline
\bottomrule
\end{tabular}
\end{table}

The prompt instructs the parser to extract all explicitly stated or
strongly implied entities, events, and states; preserve directed
relations; assign sequential identifiers by type; avoid unsupported
content; and emit JSON without surrounding prose. The complete prompt
is reproduced in Appendix~\ref{app:sec:prompt}.

\subsection{Deterministic structural validation}

Each parsed graph is checked by a deterministic validator before
scoring. The deterministic checks cover:
\begin{itemize}
  \item a non-object JSON root, missing \texttt{Nodes}/\texttt{Edges}
  objects, or a missing/non-list typed node or edge collection;
  \item missing, non-string, or duplicate identifiers within a typed
  node or edge collection;
  \item Event participants that do not reference Objects and States
  whose \texttt{object\_id} does not reference an Object;
  \item endpoints outside the legal type sets for Action, Spatial,
  Temporal, and Causal edges; and
  \item Temporal self-relations.
\end{itemize}
Final reference graphs undergo structural validation and human
verification against the schema in Appendix~\ref{app:sec:schema}. Validation is fail-fast at the file level and
does not semantically repair an invalid graph. The scorer additionally
checks global node-ID uniqueness, participant and State references,
edge endpoint existence, and parseable node/edge time spans; these
checks are emitted as audit warnings rather than silently changing the
graph.

Objects whose normalized category is \texttt{text overlay} are omitted
from the primary Object matching pools and are evaluated by a separate
soft coverage diagnostic. The scoring implementation does not apply a
second edge-level deletion pass: an edge involving an excluded overlay
therefore cannot acquire an ordinary Object endpoint alignment.

% RELEASE CHECK: the uploaded standalone validator currently encodes
% Change as Object->State, whereas the paper and parser prompt define
% State->State for the same Object. Align the validator with
% Table~\ref{app:tab:edge_schema} before packaging the code release.

\subsection{GT-caption reconstruction}
\label{app:sec:parser_fidelity}
\label{app:sec:parser_gt}

We validate semantic parsing fidelity using GT-caption reconstruction
and agreement with human parses of model-generated captions. Both use
the fixed GPT-5.5 configuration in Table~\ref{app:tab:parser_config}
and the default scoring profile in Appendix~\ref{app:sec:score}.

For the reconstruction experiment, the parser converts each GT caption
\(c_i^{\mathrm{GT}}\) into a VDSG, which is compared with its
benchmark reference graph \(G_i^*\):
\begin{equation}
s_i^{\mathrm{GT}}=
\operatorname{VDSGScore}\bigl(\mathcal{P}(c_i^{\mathrm{GT}}),G_i^*\bigr).
\end{equation}
The GT captions are generated from finalized reference graphs and
human-checked against the corresponding graphs and videos
(Appendix~\ref{app:sec:bench}). 
The resulting graph-to-caption-to-graph comparison tests whether the
parsing and scoring pipeline can recover the reference structure
when the input caption was written to express that structure.

\begin{table*}[!htbp]
\centering
\caption{Parser fidelity in GT-caption reconstruction and human-parse
agreement. Entries are mean VDSGScore components. The default GPT-5.5
parser is fixed throughout. Obj., Event, and State are composite node
scores. Temp. combines explicit temporal relations and event ordering.
Each model source contributes 50 captions.}
\label{app:tab:parser_components}
\small
\setlength{\tabcolsep}{2.5pt}
\begin{tabular*}{\textwidth}{@{\extracolsep{\fill}}l*{11}{c}@{}}
\toprule
Caption source & Overall & Node & Edge & Obj. & Event & State &
Action & Spatial & Temp. & Causal & Change \\
\midrule
\multicolumn{12}{@{}l}{\itshape GT-caption reconstruction: benchmark reference VDSGs} \\
GT captions & 0.986 & 0.993 & 0.976 & 0.998 & 0.991 & 0.991 & 0.988 & 0.955 & 0.972 & 0.981 & 0.987 \\
\midrule
\multicolumn{12}{@{}l}{\itshape Human-parse agreement: caption-derived human VDSGs} \\
GPT-5.5 & 0.900 & 0.941 & 0.839 & 0.939 & 0.957 & 0.908 & 0.840 & 0.798 & 0.900 & 0.802 & 0.828 \\
Qwen-3.6-35B-A3B & 0.903 & 0.946 & 0.839 & 0.938 & 0.964 & 0.917 & 0.832 & 0.786 & 0.910 & 0.789 & 0.858 \\
ShareGPT4V & 0.854 & 0.906 & 0.776 & 0.906 & 0.930 & 0.854 & 0.805 & 0.761 & 0.861 & 0.633 & 0.751 \\
\addlinespace[2pt]
All 150 captions & 0.886 & 0.931 & 0.818 & 0.928 & 0.951 & 0.893 & 0.826 & 0.782 & 0.890 & 0.741 & 0.812 \\
\bottomrule
\end{tabular*}
\end{table*}

Mean agreement reaches \(0.986\) Overall, \(0.993\) on Node,
and \(0.976\) on Edge (Table~\ref{app:tab:parser_components}).
Temporal, Causal, and Change reach \(0.972\), \(0.981\), and \(0.987\),
respectively, showing that the round trip recovers cross-event
dependencies and state transitions as well as node content.
These scores show the level of graph agreement attainable by the
default pipeline on graph-derived captions. The next experiment
checks parser fidelity on model outputs using human parses of the
same text as the reference.

\subsection{Human agreement on generated captions}
\label{app:sec:parser_human}

The second experiment evaluates parsing on captions produced by three
model families. We randomly sample 50 captions each from GPT-5.5,
Qwen-3.6-35B-A3B, and ShareGPT4V, yielding 150 captions from a
proprietary general-purpose model, an open-source general-purpose
model, and a specialized captioning model. Human annotators construct
a VDSG \(H_i\) from each sampled caption \(c_i\). The default
parser processes the same caption, and agreement is computed as
\begin{equation}
s_i^{\mathrm{human}}=
\operatorname{VDSGScore}\bigl(\mathcal{P}(c_i),H_i\bigr).
\end{equation}
Both graphs represent the same input text. Holding the caption fixed
lets us assess agreement on the content and relations expressed in that
text independently of whether the caption is faithful to the source
video. The model names identify caption sources. GPT-5.5 remains the
parser for all three groups.

\begin{table*}[!htbp]
\centering
\caption{Type-wise soft precision (P) and recall (R) for parser fidelity.
GT captions use benchmark reference VDSGs; the three model sources use
human VDSGs of the same captions. Values are averaged per caption.
Node P/R measure typed-node matching, and Temporal P/R measure explicit
temporal relations; the composite components are reported in
Table~\ref{app:tab:parser_components}.}
\label{app:tab:parser_precision_recall}
\small
\setlength{\tabcolsep}{6pt}
\begin{tabular*}{\textwidth}{@{\extracolsep{\fill}}l*{8}{c}@{}}
\toprule
& \multicolumn{2}{c}{GT captions} & \multicolumn{2}{c}{GPT-5.5}
& \multicolumn{2}{c}{Qwen-3.6-35B-A3B} & \multicolumn{2}{c}{ShareGPT4V} \\
\cmidrule(lr){2-3}\cmidrule(lr){4-5}\cmidrule(lr){6-7}\cmidrule(l){8-9}
Type & P & R & P & R & P & R & P & R \\
\midrule
Object & 0.997 & 0.999 & 0.928 & 0.964 & 0.926 & 0.959 & 0.893 & 0.939 \\
Event & 0.982 & 0.982 & 0.938 & 0.938 & 0.950 & 0.952 & 0.897 & 0.905 \\
State & 0.992 & 0.994 & 0.877 & 0.896 & 0.897 & 0.908 & 0.809 & 0.844 \\
Action & 0.988 & 0.987 & 0.858 & 0.836 & 0.829 & 0.846 & 0.830 & 0.803 \\
Spatial & 0.954 & 0.956 & 0.775 & 0.833 & 0.758 & 0.825 & 0.748 & 0.787 \\
Temporal & 0.970 & 0.969 & 0.867 & 0.875 & 0.875 & 0.883 & 0.837 & 0.868 \\
Causal & 0.982 & 0.980 & 0.866 & 0.771 & 0.881 & 0.749 & 0.784 & 0.584 \\
Change & 0.986 & 0.988 & 0.892 & 0.802 & 0.921 & 0.826 & 0.824 & 0.727 \\
\bottomrule
\end{tabular*}
\end{table*}

We report mean scores for each source and for all 150 captions.
Since the groups are equal in size, the aggregate is also their
equally weighted mean. Overall agreement is \(0.900\), \(0.903\),
and \(0.854\) for GPT-5.5, Qwen-3.6-35B-A3B, and ShareGPT4V
captions, respectively. Across all captions, agreement averages
\(0.886\) Overall, \(0.931\) on Node, and \(0.818\) on Edge.
Among the relation components, mean Temporal agreement is highest
(\(0.890\)) and mean Causal agreement is lowest (\(0.741\)).
Type-wise soft precision and recall in
Table~\ref{app:tab:parser_precision_recall} show that Causal recall is
lower than Causal precision for all three sources, with the largest
difference on ShareGPT4V captions (\(0.584\) vs.\ \(0.784\)).
The overall agreement supports the parser's ability to recover the
semantics of model-generated text. The component results also show
where parser--human agreement is weaker. Video-grounded caption
fidelity is evaluated separately against human judgments in
Appendix~\ref{app:sec:human}.

\FloatBarrier
\section{Full VDSGScore Specification}
\label{app:sec:score}

\subsection{Text normalization and semantic similarity}

All text is lowercased; underscores, hyphens, slashes, punctuation, and
repeated whitespace are normalized. Stop words are removed for token
comparison, common inflections are reduced, and fixed entity and
predicate aliases are canonicalized (e.g., \emph{woman} to
\emph{person}, \emph{next to} to \emph{near}, and \emph{leads to} to
\emph{causes}). Exact canonical strings receive similarity \(1\).

For non-identical strings, the lexical score \(L_m\) combines multiset
token F-score \(F_{\mathrm{tok}}\), token-set Jaccard \(J_{\mathrm{tok}}\),
character-sequence ratio \(R_{\mathrm{seq}}\), token containment \(C\),
and character-trigram Jaccard \(J_{\mathrm{char}}\):
\begin{equation}
L_m=w^m_1F_{\mathrm{tok}}+w^m_2J_{\mathrm{tok}}+
w^m_3R_{\mathrm{seq}}+w^m_4C+w^m_5J_{\mathrm{char}}.
\end{equation}
The mode-specific coefficients are given in
Table~\ref{app:tab:semantic_config}. The default \texttt{auto} backend
loads \texttt{sentence-transformers/\allowbreak all-MiniLM-L6-v2}. With its
cosine similarity \(E\), the final semantic score is
\begin{equation}
q_{\mathrm{sem}}=\max\{L_m,\,0.35L_m+0.65[ E ]_0^1\}.
\end{equation}
If the embedding package or model is unavailable, the implementation
falls back to \(L_m\) and records the fallback in its report. Two empty
strings score \(1\), one empty string scores \(0\). For optional
Object names and Event locations, two missing values score \(1\) and
exactly one missing value scores \(0.35\).

\begin{table}[!htbp]
\caption{Lexical similarity coefficients. The semantic blend uses $0.35$ lexical and $0.65$ embedding similarity, with the lexical score retained as a lower bound.}
\label{app:tab:semantic_config}
\centering
\small
\setlength{\tabcolsep}{4.5pt}
\begin{tabular*}{\columnwidth}{@{\extracolsep{\fill}}lccccc@{}}
\toprule
Mode & $F_{\mathrm{tok}}$ & $J_{\mathrm{tok}}$ & $R_{\mathrm{seq}}$ & $C$ & $J_{\mathrm{char}}$ \\
\midrule
Phrase & 0.40 & 0.15 & 0.22 & 0.15 & 0.08 \\
Label & 0.42 & 0.18 & 0.25 & 0.10 & 0.05 \\
Predicate & 0.48 & 0.15 & 0.22 & 0.10 & 0.05 \\
\bottomrule
\end{tabular*}
\end{table}

Attribute lists use maximum-weight bipartite matching under phrase-mode
\(q_{\mathrm{sem}}\). For Event participants, an agreed Object
correspondence scores one; otherwise the scorer compares the referenced
Object descriptions in label mode before applying bipartite matching. If \(T\) is the sum of matched
similarities, soft set precision and recall are \(T/n_{\mathrm{pred}}\)
and \(T/n_{\mathrm{ref}}\); their harmonic mean is the soft set
F-score.

\subsection{Temporal compatibility}

Let \(I_{\cap}\) and \(I_{\cup}\) denote interval intersection and
union, and define
\begin{equation}
c=\frac{|I_{\cap}|}{\min(|\hat I|,|I^*|)},\quad
i=\frac{|I_{\cap}|}{|I_{\cup}|},\quad
s=\frac{\min(|\hat I|,|I^*|)}{\max(|\hat I|,|I^*|)}.
\end{equation}
A span is considered coarse if it appears at least twice among the
graph's node/edge spans or occupies at least \(45\%\) of the graph
duration. The exact temporal score is
\begin{equation}
q_{\mathrm{time}}=
\begin{cases}
1, & \hat I=I^*\text{ or }I^*\supset\hat I,\\
0.95+0.05s, & \hat I\supset I^*,\\
0.86+0.10c+0.04i, & \substack{\text{partial overlap;}\\\text{both coarse}},\\
0.72c+0.28i, & \text{other partial overlap},\\
0, & \text{disjoint}.
\end{cases}
\end{equation}
Two missing spans score \(1\); one missing span scores \(0.35\).
Numeric seconds and \texttt{MM:SS}/\texttt{HH:MM:SS} strings are
accepted. The scorer canonicalizes reversed endpoints before computing
the relation.

\subsection{Node compatibility and one-to-one alignment}

For Objects, category similarity is \(1\) for canonical equality or
token containment and otherwise uses label-mode semantic similarity.
With optional name similarity \(q_{\mathrm{name}}\),
\(q_{\mathrm{label}}=\max(q_{\mathrm{cat}},
0.75q_{\mathrm{cat}}+0.25q_{\mathrm{name}})\). Object and State
compatibilities are
\begin{align}
q_o(\hat o,o) &=
0.60q_{\mathrm{label}}+
0.20q_{\mathrm{attr}}+
0.20q_{\mathrm{time}},\\
q_s(\hat s,s) &=
0.50q_{\mathrm{text}}+
0.30q_{\mathrm{object}}+
0.20q_{\mathrm{time}},
\end{align}
where \(q_{\mathrm{object}}=1\) only when the State bindings agree
under the retained Object alignment. The maximum-total-similarity
assignment is solved with the Hungarian algorithm (with a deterministic
greedy fallback when SciPy is unavailable), after which pairs below
their type threshold are discarded.

For \(x\in\{o,s\}\), let \(\mathcal M_x\) be the retained matches. Soft
precision and recall are
\begin{equation}
\begin{gathered}
P_x=
\frac{\sum_{(i,j)\in\mathcal M_x}q_x(\hat v_i,v_j^*)}
{|\hat V^x|},\\
R_x=
\frac{\sum_{(i,j)\in\mathcal M_x}q_x(\hat v_i,v_j^*)}
{|V^{x*}|},
\end{gathered}
\end{equation}
and \(F_x=2P_xR_x/(P_x+R_x)\). The predicted denominator penalizes
unsupported nodes, while the reference denominator penalizes
omissions.

\subsection{Granularity-aware Event coverage}

Event compatibility is
\begin{equation}
q_e(\hat e,e)=
0.50q_{\mathrm{desc}}+
0.25q_{\mathrm{part}}+
0.20q_{\mathrm{time}}+
0.05q_{\mathrm{loc}}.
\end{equation}
For coverage, an Event pair is admissible only if \(q_e\geq0.50\) and
\(q_{\mathrm{time}}>0\). For a base interval \(B\), candidate
intervals \(J_k\), and compatibility weights \(r_k\), the
implementation computes
\begin{equation}
\operatorname{wcov}(B)=
\frac{1}{|B|}\int_B\max\bigl(\{r_k:t\in J_k\}\cup\{0\}\bigr)\,dt.
\end{equation}
The piecewise maximum prevents overlap from being counted twice and
retains semantic match quality rather than treating every admissible
interval as equally correct. A candidate that covers \(B\) is expanded
to \(B\); a candidate contained by \(B\) is expanded when either span
is coarse; and a partially overlapping candidate is expanded only
when both spans are coarse. All other candidates are clipped to \(B\).
Missing or zero-duration base spans use the maximum candidate
compatibility.

Prediction-side and reference-side coverage are macro-averaged over
Events:
\begin{equation}
\begin{gathered}
P_e^{\mathrm{cov}}=\frac{1}{|\hat V^e|}
\sum_i\operatorname{wcov}(\hat I_i),\\
R_e^{\mathrm{cov}}=\frac{1}{|V^{e*}|}
\sum_j\operatorname{wcov}(I_j^*).
\end{gathered}
\end{equation}
Their harmonic mean \(F_e^{\mathrm{cov}}\) supports one coarse Event
matching several fine-grained Events, and vice versa. A separate,
lower Event-map threshold \(0.42\), again requiring
\(q_{\mathrm{time}}>0\), supplies the candidate endpoint sets used by
relation matching.

\subsection{Direction-aware relation matching}

An edge can match only a reference edge of the same type. Both
endpoints must align under the retained Object/State maps or the
Event-map candidate sets. Source and target roles are preserved.
Spatial endpoints may be reversed only for the symmetric whitelist
\{\emph{near}, \emph{beside}, \emph{next to}, \emph{close to},
\emph{adjacent to}, \emph{overlaps}, \emph{overlapping}\}, after
predicate canonicalization. Writing predicate, endpoint, and temporal
compatibility as \(p\), \(a\), and \(t\), edge compatibility is
\begin{equation}
q_r=
\begin{cases}
0.62p+0.38a,&\text{no time span},\\
0.50p+0.30a+0.20t,&\text{otherwise}.
\end{cases}
\end{equation}
Maximum-weight one-to-one matching is performed within each edge type
and pairs below \(0.48\) are discarded. 
For each edge type, the sum of retained pair compatibilities
serves as the soft true-positive count. Precision and recall
divide this sum by the full predicted and reference edge
counts, respectively, including unmatched edges; their harmonic
mean gives the explicit edge F-score.
Empty-edge cases are handled before matching. If both edge
sets are empty, precision, recall, and the type-wise score
are one; if only one set is empty, all three are zero.
Optional matching diagnostics remain uncomputed in these cases.
Consequently, Action,
Temporal, Causal, Change, and asymmetric Spatial relations preserve
direction.

When both graphs contain Temporal edges, the implementation
also maps each aligned predicted Event to a compatible
reference Event and compares available pairwise interval orders
(before, after, or overlap), excluding pairs with unparsable
intervals. If $S_{\mathrm{order}}$ is the fraction of consistent
comparable pairs, the Temporal score is
\begin{equation}
S_t = 0.65 F_t^{\mathrm{explicit}}
    + 0.35 S_{\mathrm{order}}.
\end{equation}
Temporal precision and recall report explicit-edge agreement.

\begin{table}[!htbp]
\caption{Fixed matching thresholds.}
\label{app:tab:thresholds}
\centering
\small
\setlength{\tabcolsep}{3pt}
\begin{tabular}{@{}p{0.31\columnwidth}cp{0.46\columnwidth}@{}}
\toprule
\raggedright Stage & Threshold & \raggedright Purpose \tabularnewline
\midrule
\raggedright Object retention & 0.45 & \raggedright One-to-one Object alignment \tabularnewline
\raggedright State retention & 0.42 & \raggedright One-to-one State alignment \tabularnewline
\raggedright Event coverage & 0.50 & \raggedright Weighted interval coverage \tabularnewline
\raggedright Event endpoint map & 0.42 & \raggedright Candidate endpoints for relations \tabularnewline
\raggedright Edge retention & 0.48 & \raggedright Per-type edge alignment \tabularnewline
\bottomrule
\end{tabular}
\end{table}

\paragraph{Execution order and failure handling.}
The scorer first builds temporal contexts, then aligns Objects, computes
Event coverage and Event endpoint candidates, aligns States using the
retained Object map, and finally aligns each edge type. It emits
per-video matches, false positives, false negatives, suspicious
low-confidence matches, and structural warnings before macro
aggregation. It does not repair JSON or alter graph content. Input
files must decode to JSON objects; missing/extra prediction filenames
are reported, and only prediction/reference filenames present on both
sides enter scoring.

\subsection{Hierarchical aggregation}

Within-type and cross-type aggregation uses normalized weighted means.
For an active component set \(\mathcal I\),
\begin{equation}
\mathcal S(\mathcal I)=
\frac{\sum_{k\in\mathcal I}w_ks_k}
{\sum_{k\in\mathcal I}w_k}.
\end{equation}
The default weights are listed in Table~\ref{app:tab:weights}; the weight
sensitivity study is reported in Appendix~\ref{app:sec:weight_sensitivity}. If a type is
absent from both graphs, it is inactive and remaining weights are
renormalized. A type present in only one graph receives zero. If an entire Node or
Edge aggregation has no active types, its score is one. Dataset-level results average video-level values rather than
pooling graph elements across videos. Overall, Node, Edge,
type-wise scores, and precision/recall are averaged over all
evaluated videos, including values assigned by the empty-set
rules. Optional diagnostics are averaged over videos for which
they are defined, excluding uncomputed entries. In particular,
Temporal explicit and interval-derived diagnostics are computed
only when both graphs contain Temporal edges.

\begin{table*}[!htbp]
\caption{Default VDSGScore profile: 12 normalized weight groups and 35 scalar weights. This profile is shared across models; the sensitivity study varies one group at a time.}
\label{app:tab:weights}
\centering
\small
\setlength{\tabcolsep}{3.5pt}
\begin{tabular}{@{}p{0.28\linewidth}p{0.41\linewidth}p{0.25\linewidth}@{}}
\toprule
\raggedright Group & \raggedright Components in order & \raggedright Weights \tabularnewline
\midrule
\raggedright Object compatibility & \raggedright label, attributes, time & \raggedright $0.60/0.20/0.20$ \tabularnewline
\raggedright State compatibility & \raggedright state text, bound Object, time & \raggedright $0.50/0.30/0.20$ \tabularnewline
\raggedright Event compatibility & \raggedright description, participants, time, location & \raggedright $0.50/0.25/$\newline$0.20/0.05$ \tabularnewline
\raggedright Timed-edge compatibility & \raggedright predicate, endpoint, time & \raggedright $0.50/0.30/0.20$ \tabularnewline
\raggedright Untimed-edge compatibility & \raggedright predicate, endpoint & \raggedright $0.62/0.38$ \tabularnewline
\raggedright Object component & \raggedright match, attributes, time & \raggedright $0.55/0.25/0.20$ \tabularnewline
\raggedright Event component & \raggedright coverage, participants, time & \raggedright $0.50/0.30/0.20$ \tabularnewline
\raggedright State component & \raggedright match, time & \raggedright $0.75/0.25$ \tabularnewline
\raggedright Node aggregation & \raggedright Object, Event, State & \raggedright $0.35/0.45/0.20$ \tabularnewline
\raggedright Temporal aggregation & \raggedright explicit, interval-derived & \raggedright $0.65/0.35$ \tabularnewline
\raggedright Edge aggregation & \raggedright Action, Spatial, Temporal, Causal, Change & \raggedright $0.25/0.20/0.25/$\newline$0.15/0.15$ \tabularnewline
\raggedright Final aggregation & \raggedright Node, Edge & \raggedright $0.60/0.40$ \tabularnewline
\bottomrule
\end{tabular}
\end{table*}

\FloatBarrier
\section{VDSG-Bench Construction and Quality Control}
\label{app:sec:bench}

\subsection{Scope and selection}

VDSG-Bench contains 500 multi-event videos of 20--300 seconds, totaling
13.8 hours. Videos come from ActivityNet/Video-ChatGPT, YouCook2,
CaReBench, Charades, Open-Sora/Pexels, and Video-MME-v2. Screening
removes unavailable or undecodable files, visually unusable clips,
static or uninformative content, and manually confirmed near
duplicates. The final selection balances duration
\([20,60)\), \([60,120)\), and \([120,300]\) seconds, nine content
domains, and the presence of interactions, temporal development,
causality, and state change.

\begin{table}[!htbp]
\caption{Macro-category distribution of the complete benchmark.}
\label{app:tab:categories}
\centering
\small
\begin{tabular}{@{}lrr@{}}
\toprule
Category & Videos & Share \\
\midrule
Culinary transformation & 98 & 19.6\% \\
Athletics & 86 & 17.2\% \\
Food preparation & 69 & 13.8\% \\
Domestic activity & 51 & 10.2\% \\
Practical work & 50 & 10.0\% \\
Open domain & 43 & 8.6\% \\
Causal reasoning & 41 & 8.2\% \\
Environmental scene & 35 & 7.0\% \\
Interpersonal activity & 27 & 5.4\% \\
\midrule
Total & 500 & 100.0\% \\
\bottomrule
\end{tabular}
\end{table}

\begin{table}[!htbp]
\caption{Reference graph statistics across all 500 videos.}
\label{app:tab:graph_stats}
\centering
\small
\setlength{\tabcolsep}{4pt}
\begin{tabular*}{\columnwidth}{@{\extracolsep{\fill}}lrrrrr@{}}
\toprule
Element & Total & Mean & Median & Min & Max \\
\midrule
All nodes & 24,375 & 48.75 & 45 & 22 & 165 \\
Object & 13,215 & 26.43 & 24 & 8 & 96 \\
Event & 7,505 & 15.01 & 14 & 4 & 54 \\
State & 3,655 & 7.31 & 7 & 3 & 17 \\
\addlinespace[2pt]
All edges & 30,805 & 61.61 & 58 & 24 & 166 \\
Action & 6,730 & 13.46 & 13 & 2 & 39 \\
Spatial & 9,685 & 19.37 & 18 & 6 & 45 \\
Temporal & 6,575 & 13.15 & 12 & 3 & 37 \\
Causal & 4,680 & 9.36 & 9 & 0 & 40 \\
Change & 3,135 & 6.27 & 6 & 0 & 16 \\
\bottomrule
\end{tabular*}
\end{table}

\subsection{Model-assisted drafting and human verification}
We use GPT-5.5~\citep{openai2026gpt55} to draft the reference VDSGs.
The drafting pipeline separates four functions: (1) perception proposes
Objects, States, attributes, and time spans; (2) event segmentation
proposes Event descriptions, participants, locations, and intervals;
(3) relation proposal adds the five directed edge types; and
(4) self-critique checks types, references, duplicates, time, causal
order, self-relations, and state transitions.

Twelve human annotators, each with at least an associate-level
education, inspect the original video in a structured interface. They
verify the draft at the element level using \emph{accept},
\emph{edit}, \emph{delete}, and \emph{add} operations. Verification
covers node existence and content, Event boundaries and participants,
State bindings, and the type, endpoints, predicate, and direction of
every relation. Ambiguous elements receive additional review and
adjudication.

\subsection{Independent quality assessment}

A stratified 50-video subset covering duration, category, graph size,
and relation types is annotated independently from a blank graph.
Two annotators construct each graph without sharing a model draft or
one another's work. Correlation-based pairwise agreement is computed
separately for typed node identity/content and for relation type,
endpoints, and direction. Node agreement is \(0.92\), and Edge
agreement is \(0.81\). This assessment is independent of the
model-assisted revision path used for the main annotation set.

\paragraph{Auxiliary reference captions.}
After the final VDSG is complete, a model generates a human-readable
dense caption from the graph and a human checks it against the final
graph and source video.

\FloatBarrier
\section{Experimental Reproducibility}
\label{app:sec:repro}

\subsection{Evaluated model configurations}

The 10 models comprise proprietary GPT-5.5, GPT-5.4-mini,
Gemini-3.1-Pro, and Gemini-3.1-Flash-Lite
\citep{openai2026gpt55,openai2026gpt54mini,
google2026gemini31pro,google2026gemini31flashlite}; open-source
Qwen-3.6-35B-A3B, GLM-4.6V-FP8, and Llama-4-Scout
\citep{yang2025qwen3,hong2025glm46v,meta2025llama4}; and
specialized ShareGPT4V, Vid2Seq, and PDVC
\citep{chen2024sharegpt4video,yang2023vid2seq,wang2021pdvc}.
The additional Qwen run without thinking yields 11 configurations.

Benchmark preprocessing uses visual input only and uniform sampling
at two frames per second. General-purpose VLMs receive image sequences
through their supported input pathways, with temperature \(0.0\) and
the default output limit; no maximum-token field is sent. Specialized
models use their released inference pathways with the shared benchmark
preprocessing. Qwen thinking and without-thinking runs differ only in
the thinking configuration.

\begin{table*}[!htbp]
\caption{Ten captioning models and 11 evaluated configurations. The additional Qwen run without thinking is marked $\dagger$.}
\label{app:tab:model_configs}
\centering
\small
\setlength{\tabcolsep}{3.5pt}
\begin{tabular}{@{}p{0.39\linewidth}p{0.12\linewidth}p{0.43\linewidth}@{}}
\toprule
\raggedright Model/checkpoint or API ID & \raggedright Run & \raggedright Configuration \tabularnewline
\midrule
\multicolumn{3}{@{}l}{\itshape Proprietary general-purpose models} \\
\raggedright \texttt{gpt-5.5} & \raggedright API & \raggedright Shared visual input and decoding profile. \tabularnewline
\raggedright \texttt{gpt-5.4-mini} & \raggedright API & \raggedright Shared visual input and decoding profile. \tabularnewline
\raggedright \texttt{gemini-3.1-pro} & \raggedright API & \raggedright Shared visual input and decoding profile. \tabularnewline
\raggedright \texttt{gemini-3.1-flash-lite} & \raggedright API & \raggedright Shared visual input and decoding profile. \tabularnewline
\addlinespace
\multicolumn{3}{@{}l}{\itshape Open-source general-purpose models} \\
\raggedright \texttt{qwen-3.6-35B-A3B} & \raggedright Local & \raggedright Thinking enabled. \tabularnewline
\raggedright \texttt{qwen-3.6-35B-A3B} & \raggedright Local & \raggedright Without thinking ($\dagger$); otherwise the same configuration. \tabularnewline
\raggedright \texttt{glm-4.6V-FP8} & \raggedright Local & \raggedright Official model pathway with shared preprocessing. \tabularnewline
\raggedright \texttt{Llama-4-Scout} & \raggedright Local & \raggedright Official model pathway with shared preprocessing. \tabularnewline
\addlinespace
\multicolumn{3}{@{}l}{\itshape Specialized dense-captioning models} \\
\raggedright \texttt{ShareGPT4V} & \raggedright Local & \raggedright Released inference pathway. \tabularnewline
\raggedright \texttt{Vid2Seq} & \raggedright Local & \raggedright Released inference pathway. \tabularnewline
\raggedright \texttt{PDVC} & \raggedright Local & \raggedright Released inference pathway. \tabularnewline
\addlinespace
\bottomrule
\end{tabular}
\end{table*}

\subsection{Metric baselines}

The baseline families and evaluation settings are listed in
Table~\ref{app:tab:baseline_configs}. Human-alignment results are
reported in Appendix~\ref{app:sec:human}.

Text-similarity and event-alignment metrics use the same human-checked
caption (Section~\ref{app:sec:bench}). AutoDQ, VDCScore, and G-VEval
use their official evaluation templates and share the same GPT-5.5
backend as the default VDSGScore parser.

\begin{table*}[!htbp]
\caption{Baseline evaluation settings. Scores are reported on each
metric's original scale.}
\label{app:tab:baseline_configs}
\centering
\small
\setlength{\tabcolsep}{3.5pt}
\begin{tabular}{@{}p{0.27\linewidth}p{0.68\linewidth}@{}}
\toprule
\raggedright Family &
\raggedright Metrics and configuration \tabularnewline
\midrule
\raggedright Text similarity &
\raggedright BLEU-4, METEOR, ROUGE-L, CIDEr, CIDEr-D,
FactVC, and EMScore~\citep{papineni2002bleu,banerjee2005meteor,
lin2004rouge,vedantam2015cider,liu2023factvc,shi2022emscore}
compare candidate and reference captions using lexical or
embedding similarity. \tabularnewline
\addlinespace[2pt]
\raggedright Event alignment &
\raggedright SODA-F1 and SODA-c-F1~\citep{fujita2020soda}
use the official implementation and the same reference caption.
\tabularnewline
\addlinespace[2pt]
\raggedright Decomposed evaluation &
\raggedright AutoDQ~\citep{wang2024tarsier} and
VDCScore~\citep{chai2025auroracap} use their official templates
with the \texttt{gpt-5.5} backend. \tabularnewline
\addlinespace[2pt]
\raggedright Holistic judging &
\raggedright G-VEval~\citep{tong2025gveval} uses its official
template with the \texttt{gpt-5.5} backend. \tabularnewline
\bottomrule
\end{tabular}
\end{table*}

\paragraph{Data and code availability.}
We will publicly release VDSG-Bench annotations and
evaluation code upon publication.

\FloatBarrier
\section{Extended Human-Alignment Study}
\label{app:sec:human}

\subsection{Protocol}

We randomly sample 80 videos from the 500-video VDSG-Bench.
For each sampled video, we collect captions from all 11
captioning configurations, yielding 880 video--caption pairs.
Each pair receives three independent semantic-fidelity ratings.

Annotators view the silent video and one anonymized caption; they do
not see the system identity, reference caption, reference graph, or any
metric score. Captions are randomized within each video for each
annotator. Annotators may replay, pause, and seek in the video. The
primary target is overall semantic fidelity on a five-point ordinal
scale:
\begin{itemize}
  \item \textbf{5}: accurate and comprehensive, with faithful events,
  participants, temporal organization, and relations;
  \item \textbf{4}: core content is faithful, with only minor omission
  or imprecision;
  \item \textbf{3}: broadly recognizable but containing an important
  omission, unsupported detail, or structural error;
  \item \textbf{2}: multiple important factual or relational errors
  substantially reduce reliability; and
  \item \textbf{1}: largely unsupported, severely incomplete, or
  misleading.
\end{itemize}
The rubric explicitly instructs annotators not to reward fluency,
length, or stylistic polish when semantic fidelity is unchanged.

Caption-level correlations use all aggregated human ratings in the
human-alignment evaluation. Within-video
Kendall \(\tau_b\) is computed separately over the 11 system outputs
for each video and then summarized by its mean and median. System-level
correlations use the 11 per-system means. Confidence intervals use
2,000 bootstrap samples with video as the resampling cluster, thereby
preserving all captions and ratings belonging to one video.

\begin{table*}[!htbp]
\caption{Human alignment at three levels. Bracketed
values are 95\% confidence intervals from 2,000 video-cluster bootstrap
replicates. $\rho$, $\tau_b$, and $r$ denote Spearman, Kendall, and
Pearson correlation, respectively.}
\label{app:tab:human_full}
\label{app:tab:human_within}
\label{app:tab:human_system}
\centering
\small
\setlength{\tabcolsep}{2pt}
\begin{tabular*}{\linewidth}{@{\extracolsep{\fill}}l*{7}{c}@{}}
\toprule
Metric & \multicolumn{3}{c}{Caption level} & \multicolumn{2}{c}{Within video} & \multicolumn{2}{c}{Model level} \\
\cmidrule(lr){2-4}\cmidrule(lr){5-6}\cmidrule(l){7-8}
 & $\rho$ & $\tau_b$ & $r$ & Mean $\tau_b$ & Median $\tau_b$ & $\rho$ & $\tau_b$ \\
\midrule
VDSGScore & \shortstack{0.857\\{[0.832, 0.877]}} & 0.706 & 0.856 & \shortstack{0.669\\{[0.639, 0.697]}} & 0.676 & \shortstack{0.945\\{[0.891, 0.991]}} & 0.855 \\
\addlinespace[1pt]
\shortstack[l]{VDSGScore\\(Qwen parser)} & \shortstack{0.763\\{[0.716, 0.804]}} & 0.610 & 0.759 & \shortstack{0.627\\{[0.580, 0.669]}} & 0.665 & \shortstack{0.936\\{[0.829, 0.980]}} & 0.855 \\
\addlinespace[1pt]
G-VEval & \shortstack{0.697\\{[0.651, 0.739]}} & 0.552 & 0.712 & \shortstack{0.614\\{[0.567, 0.657]}} & 0.664 & \shortstack{0.927\\{[0.855, 0.970]}} & 0.818 \\
\addlinespace[1pt]
VDCScore & \shortstack{0.653\\{[0.606, 0.697]}} & 0.498 & 0.680 & \shortstack{0.549\\{[0.515, 0.584]}} & 0.557 & \shortstack{0.945\\{[0.855, 0.964]}} & 0.855 \\
\addlinespace[1pt]
SODA-F1 & \shortstack{0.613\\{[0.545, 0.671]}} & 0.455 & 0.580 & \shortstack{0.510\\{[0.467, 0.553]}} & 0.541 & \shortstack{0.736\\{[0.645, 0.900]}} & 0.564 \\
\addlinespace[1pt]
SODA-c-F1 & \shortstack{0.591\\{[0.529, 0.649]}} & 0.437 & 0.583 & \shortstack{0.494\\{[0.455, 0.534]}} & 0.485 & \shortstack{0.718\\{[0.636, 0.800]}} & 0.527 \\
\addlinespace[1pt]
AutoDQ & \shortstack{0.573\\{[0.520, 0.621]}} & 0.437 & 0.607 & \shortstack{0.437\\{[0.397, 0.476]}} & 0.457 & \shortstack{0.864\\{[0.679, 0.945]}} & 0.745 \\
\addlinespace[1pt]
CIDEr & \shortstack{0.544\\{[0.485, 0.607]}} & 0.406 & 0.618 & \shortstack{0.529\\{[0.487, 0.569]}} & 0.544 & \shortstack{0.927\\{[0.855, 0.955]}} & 0.855 \\
\addlinespace[1pt]
ROUGE-L & \shortstack{0.541\\{[0.493, 0.584]}} & 0.397 & 0.589 & \shortstack{0.423\\{[0.383, 0.464]}} & 0.470 & \shortstack{0.845\\{[0.682, 0.900]}} & 0.709 \\
\addlinespace[1pt]
FactVC & \shortstack{0.520\\{[0.433, 0.595]}} & 0.395 & 0.643 & \shortstack{0.445\\{[0.387, 0.500]}} & 0.419 & \shortstack{0.527\\{[0.427, 0.645]}} & 0.418 \\
\addlinespace[1pt]
EMScore & \shortstack{0.485\\{[0.436, 0.532]}} & 0.381 & 0.514 & \shortstack{0.349\\{[0.300, 0.398]}} & 0.342 & \shortstack{0.682\\{[0.536, 0.736]}} & 0.527 \\
\addlinespace[1pt]
BLEU-4 & \shortstack{0.471\\{[0.416, 0.526]}} & 0.341 & 0.342 & \shortstack{0.419\\{[0.375, 0.461]}} & 0.452 & \shortstack{0.873\\{[0.782, 0.934]}} & 0.709 \\
\addlinespace[1pt]
METEOR & \shortstack{0.425\\{[0.369, 0.488]}} & 0.305 & 0.520 & \shortstack{0.423\\{[0.378, 0.469]}} & 0.440 & \shortstack{0.782\\{[0.618, 0.845]}} & 0.636 \\
\addlinespace[1pt]
CIDEr-D & \shortstack{0.332\\{[0.263, 0.398]}} & 0.257 & 0.086 & \shortstack{0.317\\{[0.275, 0.360]}} & 0.346 & \shortstack{0.455\\{[0.255, 0.670]}} & 0.345 \\
\addlinespace[1pt]
\shortstack[l]{VDCScore\\(accuracy)} & \shortstack{0.647\\{[0.602, 0.691]}} & 0.504 & 0.666 & \shortstack{0.568\\{[0.535, 0.601]}} & 0.593 & \shortstack{0.945\\{[0.855, 0.964]}} & 0.855 \\
\addlinespace[1pt]
\shortstack[l]{AutoDQ\\(recall)} & \shortstack{0.577\\{[0.527, 0.622]}} & 0.445 & 0.584 & \shortstack{0.473\\{[0.435, 0.510]}} & 0.468 & \shortstack{0.927\\{[0.855, 0.964]}} & 0.855 \\
\addlinespace[1pt]
\shortstack[l]{AutoDQ\\(precision)} & \shortstack{0.434\\{[0.366, 0.494]}} & 0.328 & 0.516 & \shortstack{0.300\\{[0.249, 0.349]}} & 0.337 & \shortstack{0.409\\{[0.227, 0.592]}} & 0.273 \\
\addlinespace[1pt]
\bottomrule
\end{tabular*}

\end{table*}

\subsection{Results across metrics and parsers}

Table~\ref{app:tab:human_full} reports all 17
metric configurations and variants. VDSGScore achieves the highest
caption-level Spearman correlation (\(0.857\)) and within-video
mean Kendall agreement (\(0.669\)). With Qwen-3.8-27B as the parser,
the corresponding values are \(0.763\) and \(0.627\), retaining
the lead over the evaluated baselines at both levels. Model-level
Spearman correlation is \(0.945\) with the default parser and
\(0.936\) with Qwen.

\FloatBarrier
\section{Weight Sensitivity Analysis}
\label{app:sec:weight_sensitivity}

\subsection{Protocol}

We test whether the human-alignment result depends on a narrow choice
of aggregation weights. The sweep contains the default profile and 67
logged one-factor variants spanning all 12 normalized weight groups
and 35 scalar weights: Object, Event, and State matching; their
within-type score components; Node aggregation; edge-pair matching
with and without time; explicit/derived Temporal aggregation; Edge
aggregation; and final Node/Edge aggregation.

For a target weight \(w_t\), the requested perturbation is
\(\delta\in\{-0.10,+0.10\}\). The perturbed group is normalized as
\begin{equation}
w'_t=\operatorname{clip}(w_t+\delta,0,1),\qquad
w'_j=w_j\frac{1-w'_t}{1-w_t}\quad (j\ne t).
\label{app:eq:weight_perturbation}
\end{equation}
Thus, the relative proportions of all non-target weights in that group
are preserved, while every other weight group remains unchanged. The
only clipped case is the Event-location matching weight, whose default
value \(0.05\) becomes \(0\) for the negative perturbation.

All weight profiles are evaluated on 80 videos
(880 video--caption pairs), with the parsed graphs and
aggregated human ratings held fixed. We recompute caption-level
Spearman \(\rho\), Kendall \(\tau_b\), and Pearson \(r\);
within-video Kendall \(\tau_b\); and system-level Spearman \(\rho\)
and Kendall \(\tau_b\). No weight is selected using these human
judgments; the pre-specified default remains the reported profile.

\subsection{Results}

\begin{table*}[!htbp]
\caption{Weight sensitivity on 80 videos (880 captions). Min/Max bound all logged one-factor runs within each group; Default is a single run.}
\label{app:tab:weight_sensitivity}
\label{app:tab:weight_secondary}
\centering
\small
\setlength{\tabcolsep}{2pt}
\begin{tabular*}{\linewidth}{@{\extracolsep{\fill}}lrc*{7}{r}@{}}
\toprule
Weight group & Runs & Bound & \multicolumn{3}{c}{Caption level} & \multicolumn{2}{c}{Within video} & \multicolumn{2}{c}{Model level} \\
\cmidrule(lr){4-6}\cmidrule(lr){7-8}\cmidrule(l){9-10}
 &  &  & $\rho$ & $\tau_b$ & $r$ & Mean $\tau_b$ & Med. $\tau_b$ & $\rho$ & $\tau_b$ \\
\midrule
Object match & 6 & Min & 0.848 & 0.695 & 0.849 & 0.659 & 0.668 & 0.945 & 0.855 \\
 &  & Max & 0.854 & 0.701 & 0.854 & 0.663 & 0.681 & 0.973 & 0.891 \\
\addlinespace[2pt]
Event match & 8 & Min & 0.852 & 0.699 & 0.852 & 0.657 & 0.656 & 0.945 & 0.855 \\
 &  & Max & 0.858 & 0.706 & 0.857 & 0.670 & 0.676 & 0.973 & 0.891 \\
\addlinespace[2pt]
State match & 6 & Min & 0.855 & 0.702 & 0.854 & 0.662 & 0.668 & 0.945 & 0.855 \\
 &  & Max & 0.857 & 0.705 & 0.856 & 0.671 & 0.681 & 0.945 & 0.855 \\
\addlinespace[2pt]
Object component & 6 & Min & 0.855 & 0.702 & 0.854 & 0.664 & 0.670 & 0.945 & 0.855 \\
 &  & Max & 0.859 & 0.708 & 0.857 & 0.676 & 0.695 & 0.973 & 0.891 \\
\addlinespace[2pt]
Event component & 6 & Min & 0.856 & 0.705 & 0.852 & 0.666 & 0.670 & 0.945 & 0.855 \\
 &  & Max & 0.858 & 0.706 & 0.859 & 0.674 & 0.682 & 0.945 & 0.855 \\
\addlinespace[2pt]
State component & 3 & Min & 0.857 & 0.705 & 0.854 & 0.668 & 0.675 & 0.945 & 0.855 \\
 &  & Max & 0.858 & 0.706 & 0.857 & 0.671 & 0.676 & 0.945 & 0.855 \\
\addlinespace[2pt]
Node aggregation & 6 & Min & 0.853 & 0.700 & 0.851 & 0.658 & 0.656 & 0.936 & 0.818 \\
 &  & Max & 0.860 & 0.709 & 0.860 & 0.677 & 0.676 & 0.973 & 0.891 \\
\addlinespace[2pt]
Timed-edge match & 6 & Min & 0.857 & 0.705 & 0.855 & 0.665 & 0.676 & 0.945 & 0.855 \\
 &  & Max & 0.857 & 0.705 & 0.856 & 0.672 & 0.682 & 0.945 & 0.855 \\
\addlinespace[2pt]
Untimed-edge match & 3 & Min & 0.856 & 0.704 & 0.855 & 0.666 & 0.675 & 0.945 & 0.855 \\
 &  & Max & 0.859 & 0.707 & 0.858 & 0.674 & 0.688 & 0.973 & 0.891 \\
\addlinespace[2pt]
Temporal aggregation & 4 & Min & 0.856 & 0.704 & 0.855 & 0.668 & 0.676 & 0.945 & 0.855 \\
 &  & Max & 0.858 & 0.707 & 0.856 & 0.669 & 0.676 & 0.945 & 0.855 \\
\addlinespace[2pt]
Edge aggregation & 10 & Min & 0.852 & 0.700 & 0.853 & 0.658 & 0.668 & 0.945 & 0.855 \\
 &  & Max & 0.860 & 0.708 & 0.856 & 0.675 & 0.688 & 0.945 & 0.855 \\
\addlinespace[2pt]
Final aggregation & 3 & Min & 0.855 & 0.703 & 0.848 & 0.668 & 0.675 & 0.945 & 0.855 \\
 &  & Max & 0.857 & 0.705 & 0.862 & 0.671 & 0.676 & 0.945 & 0.855 \\
\addlinespace[2pt]
\midrule
Default & 1 & Value & 0.857 & 0.706 & 0.856 & 0.669 & 0.676 & 0.945 & 0.855 \\
\bottomrule
\end{tabular*}

\end{table*}

Table~\ref{app:tab:weight_sensitivity}
reports the ranges of all seven correlation statistics for each
perturbed group. Counts refer to logged evaluations; settings with
equivalent normalized weights have the same interpretation. Human alignment is stable throughout the sweep. Across all 67
variants, caption-level Spearman \(\rho\) lies in
\([0.848,0.860]\), Kendall \(\tau_b\) in \([0.695,0.709]\), and
Pearson \(r\) in \([0.848,0.862]\), compared with \(0.857\),
\(0.706\), and \(0.856\) under the default profile. The largest
absolute decrease from the default is \(0.0094\) for caption-level
\(\rho\) and \(0.0104\) for caption-level \(\tau_b\), both produced
by reducing the attribute term in Object matching. The highest
caption-level \(\rho\), \(0.8599\), is obtained by increasing the
Object share of Node aggregation and exceeds the default by only
\(0.0025\).

The within-video mean \(\tau_b\) remains between \(0.657\) and
\(0.677\). At the system level, \(\rho\) remains at least \(0.936\)
and \(\tau_b\) at least \(0.818\) for all settings. Strong human agreement therefore persists across the tested changes
to node compatibility, relation matching, and hierarchical aggregation.

\subsection{Complete per-configuration results}
\label{app:sec:weight_full}

Tables~\ref{app:tab:weight_runs_alignment}--\ref{app:tab:weight_runs_relations}
report every logged evaluation: the default profile and 67 one-factor
perturbations. Each row reports the varied term and its actual value, together with
all seven correlation statistics.
Together with the default weights in Table~\ref{app:tab:weights} and
Eq.~\ref{app:eq:weight_perturbation}, the changed term determines
the complete normalized profile; all other groups are unchanged.
Abbreviations are attr.\ (attributes), part.\ (participants),
pred.\ (predicate), endpt.\ (endpoint), and expl.\ (explicit).
The records retain equivalent normalized settings when logged
separately, so they correspond one-to-one with the experimental files.

Changing the final Node/Edge balance from \(0.60/0.40\) to
\(0.50/0.50\) or \(0.70/0.30\) retains caption-level
\(\rho\geq0.855\) and model-level \(\rho=0.945\)
(Table~\ref{app:tab:weight_runs_relations}). The complete results
show that the observed stability extends from compatibility weights
to within-type components and final aggregation.

\begin{table*}[!htbp]
\caption{Complete weight-sensitivity results: default, node matching, and node components. All runs use the same 80 videos and 880 captions. The varied term shows default and perturbed values; correlations have four decimal places.}
\label{app:tab:weight_runs_alignment}
\label{app:tab:weight_runs_components}
\centering
\small
\setlength{\tabcolsep}{4pt}
\begin{tabular*}{\linewidth}{@{\extracolsep{\fill}}l*{7}{r}@{}}
\toprule
Varied term & \multicolumn{3}{c}{Caption level} & \multicolumn{2}{c}{Within video} & \multicolumn{2}{c}{Model level} \\
\cmidrule(lr){2-4}\cmidrule(lr){5-6}\cmidrule(l){7-8}
 & $\rho$ & $\tau_b$ & $r$ & Mean $\tau_b$ & Med. $\tau_b$ & $\rho$ & $\tau_b$ \\
\midrule
\multicolumn{8}{@{}l}{\itshape Default profile} \\
All defaults & 0.8574 & 0.7055 & 0.8559 & 0.6691 & 0.6760 & 0.9455 & 0.8545 \\
\addlinespace[3pt]
\multicolumn{8}{@{}l}{\itshape Object matching} \\
label: $0.60\!\to\!0.50$ & 0.8527 & 0.6995 & 0.8532 & 0.6618 & 0.6798 & 0.9455 & 0.8545 \\
label: $0.60\!\to\!0.70$ & 0.8534 & 0.7006 & 0.8538 & 0.6627 & 0.6737 & 0.9455 & 0.8545 \\
attr.: $0.20\!\to\!0.10$ & 0.8480 & 0.6952 & 0.8500 & 0.6603 & 0.6760 & 0.9455 & 0.8545 \\
attr.: $0.20\!\to\!0.30$ & 0.8504 & 0.6975 & 0.8526 & 0.6591 & 0.6682 & 0.9727 & 0.8909 \\
time: $0.20\!\to\!0.10$ & 0.8539 & 0.7004 & 0.8526 & 0.6620 & 0.6813 & 0.9636 & 0.8545 \\
time: $0.20\!\to\!0.30$ & 0.8497 & 0.6964 & 0.8493 & 0.6603 & 0.6751 & 0.9455 & 0.8545 \\
\addlinespace[3pt]
\multicolumn{8}{@{}l}{\itshape Event matching} \\
text: $0.50\!\to\!0.40$ & 0.8575 & 0.7052 & 0.8533 & 0.6636 & 0.6746 & 0.9455 & 0.8545 \\
text: $0.50\!\to\!0.60$ & 0.8549 & 0.7023 & 0.8572 & 0.6640 & 0.6760 & 0.9455 & 0.8545 \\
part.: $0.25\!\to\!0.15$ & 0.8568 & 0.7043 & 0.8550 & 0.6704 & 0.6751 & 0.9455 & 0.8545 \\
part.: $0.25\!\to\!0.35$ & 0.8567 & 0.7046 & 0.8548 & 0.6646 & 0.6751 & 0.9455 & 0.8545 \\
time: $0.20\!\to\!0.10$ & 0.8522 & 0.6994 & 0.8561 & 0.6570 & 0.6561 & 0.9455 & 0.8545 \\
time: $0.20\!\to\!0.30$ & 0.8569 & 0.7047 & 0.8524 & 0.6691 & 0.6760 & 0.9727 & 0.8909 \\
loc: $0.05\!\to\!0.00$ & 0.8580 & 0.7065 & 0.8566 & 0.6695 & 0.6760 & 0.9455 & 0.8545 \\
loc: $0.05\!\to\!0.15$ & 0.8532 & 0.7003 & 0.8524 & 0.6645 & 0.6742 & 0.9455 & 0.8545 \\
\addlinespace[3pt]
\multicolumn{8}{@{}l}{\itshape State matching} \\
text: $0.50\!\to\!0.40$ & 0.8563 & 0.7042 & 0.8549 & 0.6671 & 0.6812 & 0.9455 & 0.8545 \\
text: $0.50\!\to\!0.60$ & 0.8567 & 0.7045 & 0.8556 & 0.6710 & 0.6760 & 0.9455 & 0.8545 \\
object: $0.30\!\to\!0.20$ & 0.8569 & 0.7047 & 0.8555 & 0.6714 & 0.6751 & 0.9455 & 0.8545 \\
object: $0.30\!\to\!0.40$ & 0.8553 & 0.7032 & 0.8546 & 0.6636 & 0.6760 & 0.9455 & 0.8545 \\
time: $0.20\!\to\!0.10$ & 0.8563 & 0.7044 & 0.8556 & 0.6690 & 0.6751 & 0.9455 & 0.8545 \\
time: $0.20\!\to\!0.30$ & 0.8549 & 0.7021 & 0.8540 & 0.6620 & 0.6682 & 0.9455 & 0.8545 \\
\addlinespace[3pt]
\multicolumn{8}{@{}l}{\itshape Object component} \\
f1: $0.55\!\to\!0.45$ & 0.8547 & 0.7020 & 0.8550 & 0.6637 & 0.6760 & 0.9455 & 0.8545 \\
f1: $0.55\!\to\!0.65$ & 0.8593 & 0.7082 & 0.8564 & 0.6735 & 0.6812 & 0.9455 & 0.8545 \\
attr.: $0.25\!\to\!0.15$ & 0.8587 & 0.7074 & 0.8554 & 0.6760 & 0.6945 & 0.9455 & 0.8545 \\
attr.: $0.25\!\to\!0.35$ & 0.8554 & 0.7029 & 0.8559 & 0.6656 & 0.6696 & 0.9455 & 0.8545 \\
time: $0.20\!\to\!0.10$ & 0.8588 & 0.7076 & 0.8571 & 0.6724 & 0.6760 & 0.9727 & 0.8909 \\
time: $0.20\!\to\!0.30$ & 0.8555 & 0.7031 & 0.8544 & 0.6656 & 0.6812 & 0.9455 & 0.8545 \\
\addlinespace[3pt]
\multicolumn{8}{@{}l}{\itshape Event component} \\
f1: $0.50\!\to\!0.40$ & 0.8567 & 0.7048 & 0.8518 & 0.6657 & 0.6696 & 0.9455 & 0.8545 \\
f1: $0.50\!\to\!0.60$ & 0.8576 & 0.7056 & 0.8593 & 0.6720 & 0.6822 & 0.9455 & 0.8545 \\
part.: $0.30\!\to\!0.20$ & 0.8581 & 0.7065 & 0.8575 & 0.6744 & 0.6822 & 0.9455 & 0.8545 \\
part.: $0.30\!\to\!0.40$ & 0.8565 & 0.7046 & 0.8540 & 0.6662 & 0.6696 & 0.9455 & 0.8545 \\
time: $0.20\!\to\!0.10$ & 0.8568 & 0.7047 & 0.8591 & 0.6686 & 0.6760 & 0.9455 & 0.8545 \\
time: $0.20\!\to\!0.30$ & 0.8578 & 0.7061 & 0.8521 & 0.6740 & 0.6812 & 0.9455 & 0.8545 \\
\addlinespace[3pt]
\multicolumn{8}{@{}l}{\itshape State component} \\
f1: $0.75\!\to\!0.65$ & 0.8566 & 0.7045 & 0.8542 & 0.6675 & 0.6751 & 0.9455 & 0.8545 \\
f1: $0.75\!\to\!0.85$ & 0.8578 & 0.7061 & 0.8574 & 0.6706 & 0.6760 & 0.9455 & 0.8545 \\
time: $0.25\!\to\!0.15$ & 0.8578 & 0.7061 & 0.8574 & 0.6706 & 0.6760 & 0.9455 & 0.8545 \\
\addlinespace[3pt]
\bottomrule
\end{tabular*}

\end{table*}

\begin{table*}[!htbp]
\caption{Complete weight-sensitivity results: hierarchical aggregation and relation matching. All runs use the same 80 videos and 880 captions. The varied term shows default and perturbed values; correlations have four decimal places.}
\label{app:tab:weight_runs_relations}
\centering
\small
\setlength{\tabcolsep}{4pt}
\begin{tabular*}{\linewidth}{@{\extracolsep{\fill}}l*{7}{r}@{}}
\toprule
Varied term & \multicolumn{3}{c}{Caption level} & \multicolumn{2}{c}{Within video} & \multicolumn{2}{c}{Model level} \\
\cmidrule(lr){2-4}\cmidrule(lr){5-6}\cmidrule(l){7-8}
 & $\rho$ & $\tau_b$ & $r$ & Mean $\tau_b$ & Med. $\tau_b$ & $\rho$ & $\tau_b$ \\
\midrule
\multicolumn{8}{@{}l}{\itshape Node aggregation} \\
objects: $0.35\!\to\!0.25$ & 0.8531 & 0.7002 & 0.8516 & 0.6583 & 0.6633 & 0.9364 & 0.8182 \\
objects: $0.35\!\to\!0.45$ & 0.8599 & 0.7088 & 0.8592 & 0.6773 & 0.6760 & 0.9727 & 0.8909 \\
events: $0.45\!\to\!0.35$ & 0.8586 & 0.7071 & 0.8597 & 0.6740 & 0.6760 & 0.9727 & 0.8909 \\
events: $0.45\!\to\!0.55$ & 0.8544 & 0.7015 & 0.8509 & 0.6607 & 0.6633 & 0.9455 & 0.8545 \\
states: $0.20\!\to\!0.10$ & 0.8575 & 0.7052 & 0.8534 & 0.6734 & 0.6742 & 0.9455 & 0.8545 \\
states: $0.20\!\to\!0.30$ & 0.8547 & 0.7022 & 0.8562 & 0.6584 & 0.6561 & 0.9364 & 0.8182 \\
\addlinespace[3pt]
\multicolumn{8}{@{}l}{\itshape Timed-edge matching} \\
pred.: $0.50\!\to\!0.40$ & 0.8569 & 0.7050 & 0.8556 & 0.6696 & 0.6822 & 0.9455 & 0.8545 \\
pred.: $0.50\!\to\!0.60$ & 0.8573 & 0.7054 & 0.8562 & 0.6700 & 0.6760 & 0.9455 & 0.8545 \\
endpt.: $0.30\!\to\!0.20$ & 0.8572 & 0.7053 & 0.8561 & 0.6720 & 0.6760 & 0.9455 & 0.8545 \\
endpt.: $0.30\!\to\!0.40$ & 0.8570 & 0.7051 & 0.8551 & 0.6651 & 0.6760 & 0.9455 & 0.8545 \\
time: $0.20\!\to\!0.10$ & 0.8573 & 0.7054 & 0.8558 & 0.6676 & 0.6760 & 0.9455 & 0.8545 \\
time: $0.20\!\to\!0.30$ & 0.8567 & 0.7047 & 0.8557 & 0.6696 & 0.6760 & 0.9455 & 0.8545 \\
\addlinespace[3pt]
\multicolumn{8}{@{}l}{\itshape Untimed-edge matching} \\
pred.: $0.62\!\to\!0.52$ & 0.8559 & 0.7036 & 0.8546 & 0.6656 & 0.6751 & 0.9455 & 0.8545 \\
pred.: $0.62\!\to\!0.72$ & 0.8586 & 0.7072 & 0.8576 & 0.6739 & 0.6884 & 0.9727 & 0.8909 \\
endpt.: $0.38\!\to\!0.28$ & 0.8586 & 0.7072 & 0.8576 & 0.6739 & 0.6884 & 0.9727 & 0.8909 \\
\addlinespace[3pt]
\multicolumn{8}{@{}l}{\itshape Temporal aggregation} \\
expl.: $0.65\!\to\!0.55$ & 0.8583 & 0.7066 & 0.8554 & 0.6680 & 0.6760 & 0.9455 & 0.8545 \\
expl.: $0.65\!\to\!0.75$ & 0.8560 & 0.7039 & 0.8562 & 0.6691 & 0.6760 & 0.9455 & 0.8545 \\
order: $0.35\!\to\!0.25$ & 0.8560 & 0.7039 & 0.8562 & 0.6691 & 0.6760 & 0.9455 & 0.8545 \\
order: $0.35\!\to\!0.45$ & 0.8583 & 0.7066 & 0.8554 & 0.6680 & 0.6760 & 0.9455 & 0.8545 \\
\addlinespace[3pt]
\multicolumn{8}{@{}l}{\itshape Edge aggregation} \\
action: $0.25\!\to\!0.15$ & 0.8569 & 0.7048 & 0.8546 & 0.6709 & 0.6822 & 0.9455 & 0.8545 \\
action: $0.25\!\to\!0.35$ & 0.8559 & 0.7037 & 0.8564 & 0.6705 & 0.6688 & 0.9455 & 0.8545 \\
spatial: $0.20\!\to\!0.10$ & 0.8578 & 0.7055 & 0.8565 & 0.6660 & 0.6760 & 0.9455 & 0.8545 \\
spatial: $0.20\!\to\!0.30$ & 0.8545 & 0.7023 & 0.8540 & 0.6662 & 0.6812 & 0.9455 & 0.8545 \\
temporal: $0.25\!\to\!0.15$ & 0.8525 & 0.6995 & 0.8547 & 0.6584 & 0.6737 & 0.9455 & 0.8545 \\
temporal: $0.25\!\to\!0.35$ & 0.8597 & 0.7080 & 0.8557 & 0.6746 & 0.6883 & 0.9455 & 0.8545 \\
causal: $0.15\!\to\!0.05$ & 0.8569 & 0.7049 & 0.8541 & 0.6736 & 0.6822 & 0.9455 & 0.8545 \\
causal: $0.15\!\to\!0.25$ & 0.8549 & 0.7025 & 0.8564 & 0.6651 & 0.6742 & 0.9455 & 0.8545 \\
change: $0.15\!\to\!0.05$ & 0.8565 & 0.7044 & 0.8565 & 0.6667 & 0.6813 & 0.9455 & 0.8545 \\
change: $0.15\!\to\!0.25$ & 0.8537 & 0.7008 & 0.8534 & 0.6614 & 0.6682 & 0.9455 & 0.8545 \\
\addlinespace[3pt]
\multicolumn{8}{@{}l}{\itshape Final Node/Edge aggregation} \\
node: $0.60\!\to\!0.50$ & 0.8567 & 0.7047 & 0.8616 & 0.6675 & 0.6760 & 0.9455 & 0.8545 \\
node: $0.60\!\to\!0.70$ & 0.8553 & 0.7032 & 0.8476 & 0.6710 & 0.6751 & 0.9455 & 0.8545 \\
edge: $0.40\!\to\!0.30$ & 0.8553 & 0.7032 & 0.8476 & 0.6710 & 0.6751 & 0.9455 & 0.8545 \\
\addlinespace[3pt]
\bottomrule
\end{tabular*}

\end{table*}

\FloatBarrier
\section{Controlled Structural Perturbations}
\label{app:sec:perturb}

\subsection{Construction}

Each of 11 operators is applied to 50 clean captions, yielding 550
single-error captions. The clean caption is identical to the reference
caption. The operator edits the caption text directly while preserving
all unrelated content; both clean and perturbed captions are converted
to VDSGs with the same parser. Operators are designed to introduce one
targeted semantic or structural error while minimizing incidental
changes.

\begin{table*}[!htbp]
\caption{Controlled perturbation operators. Each edit targets one semantic or structural error while preserving unrelated caption content.}
\label{app:tab:pert_defs}
\centering
\small
\setlength{\tabcolsep}{3.5pt}
\begin{tabular}{@{}p{0.27\linewidth}p{0.13\linewidth}p{0.54\linewidth}@{}}
\toprule
\raggedright Perturbation & \raggedright Target & \raggedright Caption edit and controlled content \tabularnewline
\midrule
\raggedright Object omission & \raggedright Object & \raggedright Remove one salient Object mention while retaining other entities and event order. \tabularnewline
\raggedright Object hallucination & \raggedright Object & \raggedright Insert one unsupported Object while retaining existing events and relations. \tabularnewline
\raggedright Attribute corruption & \raggedright Object & \raggedright Replace one visible attribute while retaining Object identity and relations. \tabularnewline
\raggedright Event omission & \raggedright Event & \raggedright Remove one salient Event; retain the content and order of other events. \tabularnewline
\raggedright Event hallucination & \raggedright Event & \raggedright Insert one unsupported Event without changing existing events. \tabularnewline
\raggedright State corruption & \raggedright State & \raggedright Replace one persistent condition while retaining its bound Object and unaffected events. \tabularnewline
\raggedright Agent--patient swap & \raggedright Action & \raggedright Exchange acting and affected participants; retain the Objects, action, and time. \tabularnewline
\raggedright Spatial reversal & \raggedright Spatial & \raggedright Reverse one asymmetric spatial relation; retain the Objects and time span. \tabularnewline
\raggedright Temporal reversal & \raggedright Temporal & \raggedright Reverse the order of two Events; retain their content and participants. \tabularnewline
\raggedright Causal corruption & \raggedright Causal & \raggedright Reverse or replace one causal dependency; retain source and consequence content. \tabularnewline
\raggedright Change corruption & \raggedright Change & \raggedright Replace or reverse one state transition; retain Object and State mentions. \tabularnewline
\bottomrule
\end{tabular}
\end{table*}

A metric detects a perturbation if its perturbed score is strictly
lower than its clean score. For VDSGScore, the target-component
decrease is computed relative to the clean score of one. As shown in
Table~\ref{app:tab:pert_results}, every operator decreases its intended
component on average. The only six missed cases are three Temporal
reversals and three Causal corruptions.

\begin{table*}[!htbp]
\caption{Error detection counts and mean decrease in the target component of VDSGScore. Target components follow Table~\ref{app:tab:pert_defs}; decreases are $1-S_{\mathrm{target}}$.}
\label{app:tab:pert_results}
\centering
\small
\setlength{\tabcolsep}{3pt}
\begin{tabular}{@{}lccccc@{}}
\toprule
Perturbation & VDSGScore & AutoDQ & G-VEval & VDCScore & \shortstack{Target\\decrease} \\
\midrule
Object omission & 50/50 & 12/50 & 7/50 & 38/50 & 0.015 \\
Object hallucination & 50/50 & 15/50 & 20/50 & 30/50 & 0.016 \\
Attribute corruption & 50/50 & 14/50 & 12/50 & 38/50 & 0.005 \\
Event omission & 50/50 & 24/50 & 14/50 & 39/50 & 0.028 \\
Event hallucination & 50/50 & 31/50 & 10/50 & 30/50 & 0.022 \\
State corruption & 50/50 & 12/50 & 4/50 & 33/50 & 0.053 \\
Agent--patient swap & 50/50 & 8/50 & 7/50 & 32/50 & 0.106 \\
Spatial reversal & 50/50 & 12/50 & 5/50 & 29/50 & 0.063 \\
Temporal reversal & 47/50 & 7/50 & 1/50 & 28/50 & 0.076 \\
Causal corruption & 47/50 & 10/50 & 0/50 & 32/50 & 0.122 \\
Change corruption & 50/50 & 15/50 & 0/50 & 32/50 & 0.012 \\
\midrule
Total & 544/550 & 160/550 & 80/550 & 361/550 & -- \\
Rate & 98.9\% & 29.1\% & 14.5\% & 65.6\% & -- \\
\bottomrule
\end{tabular}
\end{table*}

\subsection{Cumulative severity}

The severity set forms 50 chains. Each chain accumulates one, two, and
three non-overlapping structural errors on the same clean caption. All
50 chains satisfy the expected monotonic ordering. The Edge decrease
is consistently larger than the Node decrease, matching the structural
focus of these corruptions. Table~\ref{app:tab:severity} provides the numerical trajectory
underlying Fig.~\ref{fig:perturbation_analysis}(c) in the main paper.

\begin{table}[!htbp]
\caption{Mean scores and decreases as structural errors accumulate over
50 chains. Decreases are relative to the clean reference.}
\label{app:tab:severity}
\centering
\small
\setlength{\tabcolsep}{4pt}
\begin{tabular*}{\columnwidth}{@{\extracolsep{\fill}}lrrrr@{}}
\toprule
& \multicolumn{4}{c@{}}{Number of errors} \\
\cmidrule(l){2-5}
Measure & 0 & 1 & 2 & 3 \\
\midrule
Overall & 1.000 & 0.978 & 0.974 & 0.967 \\
Node & 1.000 & 0.990 & 0.987 & 0.981 \\
Edge & 1.000 & 0.962 & 0.954 & 0.946 \\
\addlinespace[2pt]
$\Delta$ Overall & 0.000 & 0.022 & 0.026 & 0.033 \\
$\Delta$ Node & 0.000 & 0.010 & 0.013 & 0.019 \\
$\Delta$ Edge & 0.000 & 0.038 & 0.046 & 0.054 \\
\bottomrule
\end{tabular*}
\end{table}

\FloatBarrier
\section{Complete Benchmark Diagnostics}
\label{app:sec:full_results}

Table~\ref{app:tab:full_diagnostics} reports the complete
model-level diagnostics used in the main paper. Scores, precision, and
recall are macro-averaged over the complete 500-video benchmark.
\(\dagger\) denotes Qwen without thinking. Node and Edge count ratios are the predicted/reference element
counts, computed per video and then macro-averaged. The Node count
excludes text-overlay Objects, consistently with Object scoring.
These ratios describe graph size and do not enter the Overall score.

\begin{table*}[!htbp]
\caption{Complete model-level VDSGScore diagnostics over 500 videos.
P and R denote soft precision and recall. Temporal P and R refer to
explicit edges, and the Temporal score also includes interval-derived order.
G5.5 = GPT-5.5, G3P = Gemini-3.1-Pro, G5m = GPT-5.4-mini,
G3F = Gemini-3.1-Flash-Lite, Qwen = Qwen-3.6-35B-A3B,
GLM = GLM-4.6V-FP8, SG4V = ShareGPT4V, L4S = Llama-4-Scout, and
V2S = Vid2Seq. \(\dagger\) denotes Qwen without thinking.}
\label{app:tab:full_diagnostics}
\centering
\small
\setlength{\tabcolsep}{2.5pt}
\begin{tabular*}{\textwidth}{@{\extracolsep{\fill}}l*{11}{r}@{}}
\toprule
Metric & G5.5 & G3P & G5m & G3F & Qwen & GLM & Qwen$^\dagger$ & SG4V & L4S & V2S & PDVC \\
\midrule
\multicolumn{12}{@{}l}{\textit{Summary}} \\
Overall & 0.572 & 0.567 & 0.557 & 0.542 & 0.539 & 0.539 & 0.529 & 0.478 & 0.462 & 0.297 & 0.158 \\
Node & 0.670 & 0.650 & 0.649 & 0.629 & 0.622 & 0.633 & 0.618 & 0.589 & 0.569 & 0.379 & 0.234 \\
Edge & 0.426 & 0.443 & 0.419 & 0.410 & 0.415 & 0.398 & 0.395 & 0.312 & 0.302 & 0.174 & 0.043 \\
\midrule
\multicolumn{12}{@{}l}{\textit{Node diagnostics}} \\
Object score & 0.702 & 0.636 & 0.668 & 0.593 & 0.623 & 0.660 & 0.644 & 0.636 & 0.583 & 0.458 & 0.404 \\
Object F1 & 0.699 & 0.596 & 0.656 & 0.535 & 0.589 & 0.636 & 0.627 & 0.624 & 0.528 & 0.267 & 0.163 \\
Object P & 0.730 & 0.787 & 0.760 & 0.790 & 0.776 & 0.770 & 0.746 & 0.695 & 0.753 & 0.703 & 0.681 \\
Object R & 0.687 & 0.495 & 0.589 & 0.418 & 0.491 & 0.556 & 0.558 & 0.583 & 0.423 & 0.181 & 0.096 \\
\addlinespace[1.5pt]
Event score & 0.686 & 0.696 & 0.675 & 0.689 & 0.662 & 0.660 & 0.642 & 0.610 & 0.608 & 0.364 & 0.145 \\
Event F1 & 0.531 & 0.542 & 0.509 & 0.529 & 0.484 & 0.484 & 0.449 & 0.401 & 0.402 & 0.204 & 0.037 \\
Event P & 0.511 & 0.572 & 0.511 & 0.589 & 0.507 & 0.525 & 0.446 & 0.426 & 0.433 & 0.323 & 0.131 \\
Event R & 0.562 & 0.525 & 0.515 & 0.489 & 0.476 & 0.464 & 0.471 & 0.393 & 0.401 & 0.163 & 0.023 \\
\addlinespace[1.5pt]
State score & 0.578 & 0.571 & 0.558 & 0.558 & 0.531 & 0.524 & 0.515 & 0.458 & 0.454 & 0.276 & 0.137 \\
State F1 & 0.467 & 0.458 & 0.446 & 0.440 & 0.439 & 0.409 & 0.437 & 0.339 & 0.337 & 0.183 & 0.066 \\
State P & 0.434 & 0.494 & 0.442 & 0.490 & 0.466 & 0.442 & 0.435 & 0.330 & 0.379 & 0.288 & 0.188 \\
State R & 0.520 & 0.446 & 0.465 & 0.416 & 0.430 & 0.400 & 0.456 & 0.363 & 0.326 & 0.150 & 0.042 \\
\midrule
\multicolumn{12}{@{}l}{\textit{Edge diagnostics}} \\
Action score & 0.326 & 0.346 & 0.306 & 0.311 & 0.328 & 0.292 & 0.307 & 0.225 & 0.208 & 0.124 & 0.016 \\
Action P & 0.273 & 0.348 & 0.284 & 0.328 & 0.335 & 0.308 & 0.284 & 0.222 & 0.221 & 0.184 & 0.060 \\
Action R & 0.428 & 0.363 & 0.351 & 0.317 & 0.340 & 0.296 & 0.352 & 0.241 & 0.222 & 0.103 & 0.010 \\
\addlinespace[1.5pt]
Spatial score & 0.362 & 0.322 & 0.328 & 0.292 & 0.315 & 0.340 & 0.322 & 0.287 & 0.246 & 0.110 & 0.020 \\
Spatial P & 0.332 & 0.394 & 0.332 & 0.396 & 0.385 & 0.381 & 0.352 & 0.299 & 0.322 & 0.242 & 0.083 \\
Spatial R & 0.407 & 0.283 & 0.332 & 0.241 & 0.278 & 0.318 & 0.306 & 0.286 & 0.211 & 0.078 & 0.012 \\
\addlinespace[1.5pt]
Temporal score & 0.499 & 0.578 & 0.541 & 0.524 & 0.544 & 0.513 & 0.508 & 0.413 & 0.418 & 0.252 & 0.091 \\
Temporal P & 0.323 & 0.508 & 0.416 & 0.468 & 0.448 & 0.426 & 0.361 & 0.263 & 0.286 & 0.270 & 0.061 \\
Temporal R & 0.529 & 0.490 & 0.504 & 0.400 & 0.453 & 0.392 & 0.464 & 0.321 & 0.317 & 0.116 & 0.009 \\
Temporal explicit & 0.392 & 0.481 & 0.444 & 0.413 & 0.437 & 0.393 & 0.393 & 0.280 & 0.279 & 0.171 & 0.021 \\
Temporal derived & 0.696 & 0.758 & 0.721 & 0.729 & 0.741 & 0.735 & 0.722 & 0.660 & 0.680 & 0.500 & 0.319 \\
\addlinespace[1.5pt]
Causal score & 0.433 & 0.443 & 0.410 & 0.425 & 0.369 & 0.353 & 0.323 & 0.235 & 0.239 & 0.153 & 0.018 \\
Causal P & 0.396 & 0.452 & 0.401 & 0.456 & 0.380 & 0.382 & 0.310 & 0.236 & 0.268 & 0.202 & 0.045 \\
Causal R & 0.492 & 0.452 & 0.436 & 0.415 & 0.372 & 0.347 & 0.350 & 0.246 & 0.237 & 0.134 & 0.013 \\
\addlinespace[1.5pt]
Change score & 0.548 & 0.546 & 0.539 & 0.538 & 0.527 & 0.510 & 0.527 & 0.403 & 0.408 & 0.243 & 0.076 \\
Change P & 0.498 & 0.566 & 0.523 & 0.575 & 0.541 & 0.527 & 0.506 & 0.383 & 0.440 & 0.350 & 0.181 \\
Change R & 0.636 & 0.560 & 0.584 & 0.533 & 0.543 & 0.525 & 0.575 & 0.455 & 0.418 & 0.211 & 0.054 \\
\midrule
\multicolumn{12}{@{}l}{\textit{Count ratios}} \\
Node count ratio & 1.219 & 0.792 & 0.967 & 0.696 & 0.809 & 0.827 & 0.997 & 1.010 & 0.857 & 0.324 & 0.153 \\
Edge count ratio & 1.449 & 0.943 & 1.147 & 0.847 & 0.954 & 0.944 & 1.162 & 1.098 & 0.996 & 0.385 & 0.102 \\
\bottomrule
\end{tabular*}
\end{table*}

\FloatBarrier
\subsection{Category-wise performance}
\label{app:sec:category_results}

\begin{figure*}[!htbp]
\centering
\includegraphics[width=\textwidth]{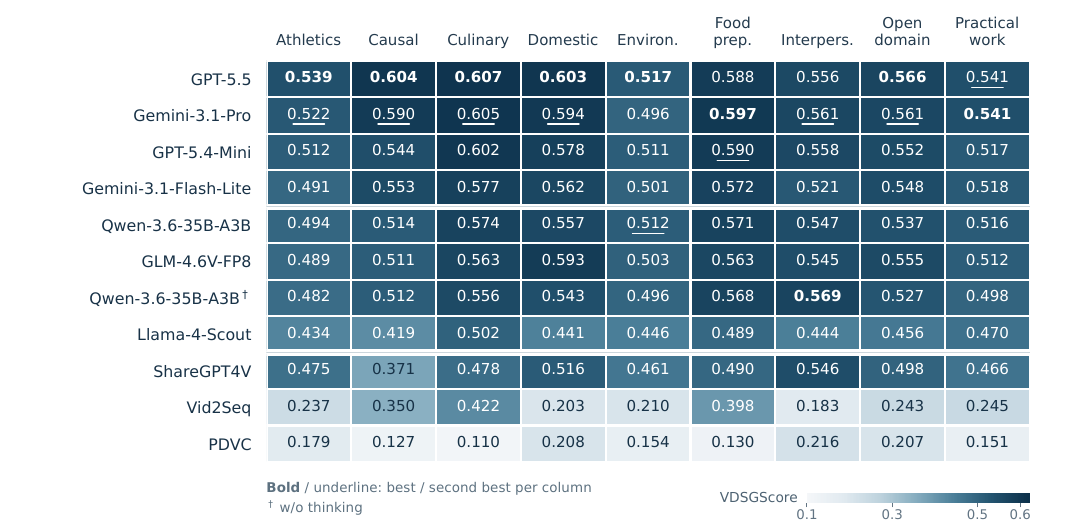}
\caption{Category-wise VDSGScore on VDSG-Bench.  Each cell reports
the mean Overall score for one model and video category.  Bold and
underlined values denote the best and second-best results in each
category, respectively.  \(\dagger\) denotes the
additional Qwen run without thinking.}
\label{fig:category_performance}
\end{figure*}

Among the 10 primary models, GPT-5.5 leads six of nine categories
and Gemini-3.1-Pro the other three. Each category's model ranking
correlates strongly with the full-benchmark ranking
(Spearman \(\rho=0.818\)--\(0.988\)), showing that the aggregate
ordering extends across diverse content domains. The heatmap also
identifies domain sensitivity: Vid2Seq's highest and lowest category
scores differ by \(0.239\).

The type-wise results in Table~\ref{tab:main_results} of the main paper further distinguish
the leading models: GPT-5.5 leads Node, Object, State, Spatial, and
Change, while Gemini-3.1-Pro leads Edge, Event, Action, Temporal,
and Causal. Qwen-3.6-35B-A3B and GLM-4.6V-FP8 both reach
\(0.539\) Overall, close to Gemini-3.1-Flash-Lite (\(0.542\)),
with different strengths in Temporal and Spatial relations.
Together, the component and category results expose shared
structural weaknesses and model-specific strengths.

\subsection{Per-configuration baseline scores}

Table~\ref{app:tab:baseline_scores} reports mean metric scores for each of the 11 captioning configurations
on VDSG-Bench. Correlations with human judgments are reported in
Appendix~\ref{app:sec:human}.

\begin{table*}[!htbp]
\caption{Mean scores by metric and captioning configuration on
VDSG-Bench. Each row uses the metric's original scale.
Model abbreviations follow Table~\ref{app:tab:full_diagnostics}.}
\label{app:tab:baseline_scores}
\centering
\small
\setlength{\tabcolsep}{2.5pt}
\begin{tabular*}{\textwidth}{@{\extracolsep{\fill}}l*{11}{r}@{}}
\toprule
Metric & G5.5 & G3P & G5m & G3F & Qwen & GLM &
Qwen$^\dagger$ & SG4V & L4S & V2S & PDVC \\
\midrule
\multicolumn{12}{@{}l}{\textit{Text similarity}} \\
BLEU-4   & 0.051 & 0.038 & 0.038 & 0.020 & 0.032 & 0.037 & 0.065 & 0.011 & 0.024 & 0.000 & 0.000 \\
METEOR   & 0.448 & 0.296 & 0.363 & 0.248 & 0.292 & 0.316 & 0.389 & 0.361 & 0.291 & 0.041 & 0.043 \\
ROUGE-L  & 0.210 & 0.208 & 0.207 & 0.199 & 0.216 & 0.204 & 0.221 & 0.103 & 0.178 & 0.057 & 0.060 \\
CIDEr    & 3.411 & 3.050 & 3.105 & 2.851 & 3.167 & 3.024 & 3.374 & 2.463 & 2.295 & 0.595 & 0.165 \\
CIDEr-D  & 0.100 & 0.022 & 0.075 & 0.021 & 0.023 & 0.049 & 0.081 & 0.000 & 0.073 & 0.000 & 0.000 \\
FactVC   & 0.644 & 0.669 & 0.633 & 0.672 & 0.672 & 0.656 & 0.668 & 0.633 & 0.633 & 0.461 & 0.410 \\
EMScore  & 0.663 & 0.676 & 0.661 & 0.676 & 0.672 & 0.651 & 0.671 & 0.651 & 0.651 & 0.644 & 0.597 \\
\addlinespace[3pt]
\multicolumn{12}{@{}l}{\textit{Event alignment}} \\
SODA-F1   & 0.059 & 0.088 & 0.075 & 0.058 & 0.068 & 0.060 & 0.056 & 0.027 & 0.011 & 0.014 & 0.017 \\
SODA-c-F1 & 0.113 & 0.151 & 0.135 & 0.105 & 0.152 & 0.136 & 0.132 & 0.113 & 0.042 & 0.036 & 0.059 \\
\addlinespace[3pt]
\multicolumn{12}{@{}l}{\textit{Model-based}} \\
AutoDQ   & 0.578 & 0.541 & 0.524 & 0.519 & 0.562 & 0.490 & 0.565 & 0.369 & 0.402 & 0.122 & 0.010 \\
VDCScore & 2.602 & 1.879 & 2.038 & 1.474 & 1.938 & 1.835 & 2.182 & 1.623 & 1.316 & 0.397 & 0.141 \\
G-VEval  & 78.837 & 73.340 & 75.695 & 65.408 & 76.768 & 65.000 & 74.920 & 30.888 & 30.200 & 11.256 & 0.203 \\
\midrule
VDSGScore & 0.572 & 0.567 & 0.557 & 0.542 & 0.539 & 0.539 & 0.529 & 0.478 & 0.462 & 0.297 & 0.158 \\
\bottomrule
\end{tabular*}
\end{table*}

% Flush the pending full-width floats, then start Appendix J at full column height.
\clearpage
\clearpage
\FloatBarrier
\section{Caption-to-VDSG Parser Prompt}
\label{app:sec:prompt}

The following reproduces the supplied extraction prompt, with line
wrapping and decorative separators adapted for typesetting. The
caption replaces the final \texttt{\{caption\}} placeholder.

\begingroup
\small
\begin{Verbatim}[breaklines=true,breakanywhere=true,fontsize=\small]
You are a structured information extraction engine specializing in Video
  Directed Scene Graph (VDSG) construction.

A VDSG is defined as VDSG = (N, E) where:
  N = {Object Nodes, Event Nodes, State Nodes}
  E = {Spatial Edges, Action Edges, Temporal Edges, Causal Edges, Change
    Edges}

--------------------------------------------------------------------
## NODE SCHEMAS
--------------------------------------------------------------------

Object Node:
  { "id": "o<int>", "category": "<str>", "name": "<str>"  | null,
    "attributes": ["<str>", ...] | null, "time_span": [<start_time>,
    <end_time>] }

  category guidelines:
  - Use the most specific noun that applies (e.g. "drum" not
    "instrument", "barricade" not "barrier").
  - For on-screen text overlays (titles, captions, statistics displayed
    in the video), use category "text_overlay" and put the verbatim text
    in "attributes" (truncate to 60 chars if necessary).
  - Merge the same visual entities into one node. Do NOT merge multiple
    distinct visual entities into one node.

  attributes guidelines:
  - List only directly observable, discriminative properties (color,
    size, material, pattern, pose, condition).
  - Do NOT include relational or locative properties here (those belong
    in Spatial Edges).

Event Node:
  { "id": "e<int>", "description": "<verb phrase describing the
    action/event>", "participants": ["<object_id>", ...], "time_span":
    [<start_time>, <end_time>], "location": "<str>" | null }

State Node:
  { "id": "s<int>", "object_id": "<object_id>", "state_value": "<str>",
    "time_span": [<start_time>, <end_time>] }

  state_value guidelines:
  - Describe a persistent condition or result (e.g. "dyed green", "under
    prohibition", "celebrating", "scared").
  - object_id MUST reference an existing Object Node id.

--------------------------------------------------------------------
## EDGE SCHEMAS
--------------------------------------------------------------------

Spatial Edge:
  { "type": "spatial", "id": "sp<int>", "source": "<object_id>",
    "target": "<object_id>", "predicate": "<spatial relation>",
    "time_span": [<start_time>, <end_time>] }

Action Edge:
  { "type": "action", "id": "ac<int>", "source": "<object_id>",
    "target": "<object_id>", "predicate": "<verb>", "time_span":
    [<start_time>, <end_time>] }
  source = agent (the entity performing the action)
  target = patient (the entity receiving the action)

Temporal Edge:
  { "type": "temporal", "id": "te<int>", "source": "<event_id>",
    "target": "<event_id>", "predicate":
    "<before|after|during|overlaps|meets|...>" }
  Chain temporal edges sequentially to represent narrative order.
  Do NOT create a temporal edge between an event and itself.

Causal Edge:
  { "type": "causal", "id": "ca<int>", "source": "<event_id>", "target":
    "<event_id> | <state_id>", "predicate":
    "<causes|enables|prevents|leads to|...>" }
  Use "causes"  when the source directly produces the target.
  Use "enables" when the source creates a precondition for the target.
  Use "prevents" when the source inhibits the target.
  Use "leads to" for indirect or narrative causation.

Change Edge:
  { "type": "change", "id": "ch<int>", "source": "<state_id>", "target":
    "<state_id>", "predicate": "<changes to|transforms into|...>",
    "time_span": [<start_time>, <end_time>] }
  The corresponding State Node must already exist in "states".

--------------------------------------------------------------------
## HARD RULES
--------------------------------------------------------------------

1. Extract ALL entities, events, and states explicitly or strongly
  implied by the caption. Do not omit minor objects if they participate
  in a relation.
2. Every participant id in an Event Node MUST reference an existing
  Object Node id.
3. Every State Node's object_id MUST reference an existing Object Node
  id.
4. Every edge source/target MUST reference an existing node id.
5. time_span values are [HH:MM:SS - HH:MM:SS].
6. Do NOT hallucinate entities not mentioned or clearly implied in the
  caption.
7. Preserve directionality: edges are directed (source -> target).
8. Assign ids sequentially per type: o1, o2... / e1, e2... / s1, s2... /
  sp1... / ac1... / te1... / ca1... / ch1...
9. Output ONLY valid JSON -- no markdown fences, no commentary, no
  trailing commas.

--------------------------------------------------------------------
## OUTPUT FORMAT (STRICT JSON -- NO MARKDOWN, NO EXPLANATION)
--------------------------------------------------------------------

{
  "Nodes": {
    "objects": [
      {"id": "o1", "category": "<most specific noun>", "name": "<proper
        name or null>", "attributes": ["<property>", "..."],
        "time_span": [<start_time>, <end_time>]},
      ...
    ],
    "events": [
      {"id": "e1", "description": "<verb phrase>", "participants":
        ["<object_id>", "..."], "time_span": [<start_time>, <end_time>],
        "location": "<place string or null>"},
      ...
    ],
    "states": [
      {"id": "s1", "object_id": "<object_id>", "state_value":
        "<persistent condition>", "time_span": [<start_time>,
        <end_time>]},
      ...
    ]
  },
  "Edges": {
    "action": [
      {"type": "action", "id": "ac1", "source": "<object_id>", "target":
        "<object_id>", "predicate": "<verb>", "time_span":
        [<start_time>, <end_time>]},
      ...
    ],
    "spatial": [
      {"type": "spatial", "id": "sp1", "source": "<object_id>",
        "target": "<object_id>", "predicate": "<spatial relation>",
        "time_span": [<start_time>, <end_time>]},
      ...
    ],
    "temporal": [
      {"type": "temporal", "id": "te1", "source": "<event_id>",
        "target": "<event_id>", "predicate":
        "<before|after|during|overlaps|meets|...>"},
      ...
    ],
    "causal": [
      {"type": "causal", "id": "ca1", "source": "<event_id>", "target":
        "<event_id or state_id>", "predicate":
        "<causes|enables|prevents|leads to|...>"},
      ...
    ],
    "change": [
      {"type": "change", "id": "ch1", "source": "<state_id>", "target":
        "<state_id>", "predicate": "<changes to|transforms into>",
        "time_span": [<start_time>, <end_time>]},
      ...
    ]
  }
}

--------------------------------------------------------------------
## CAPTION TO EXTRACT
--------------------------------------------------------------------

{caption}
\end{Verbatim}
\endgroup

\end{document}